\documentclass{article}
\usepackage{iclr2027_conference,times}

\usepackage{amsmath,amsfonts,bm}

\def\eqref#1{equation~\ref{#1}}

\def\1{\bm{1}}

\DeclareMathAlphabet{\mathsfit}{\encodingdefault}{\sfdefault}{m}{sl}
\SetMathAlphabet{\mathsfit}{bold}{\encodingdefault}{\sfdefault}{bx}{n}

\newcommand{\KL}{D_{\mathrm{KL}}}

\DeclareMathOperator*{\argmin}{arg\,min}

\usepackage{amsmath}
\usepackage{amssymb}
\usepackage{amsfonts}
\usepackage{amsthm}
\usepackage{algorithm}
\usepackage{algpseudocode}
\usepackage{array}
\usepackage{booktabs}
\usepackage{graphicx}
\usepackage{longtable}
\usepackage{multirow}
\newcommand{\shd}{\cellcolor{black!8}}
\usepackage{colortbl}
\usepackage{wrapfig}
\usepackage{tikz}
\usetikzlibrary{arrows.meta}
\usepackage{url}
\usepackage{hyperref}
\hypersetup{
    colorlinks=true,
    linkcolor=red,
    citecolor=blue,
    urlcolor=blue
}
\usepackage{cleveref}
\usepackage{xspace}
\usepackage{mathtools}
\usepackage{subcaption}

\newcolumntype{L}[1]{>{\raggedright\arraybackslash}p{#1}}

\newcommand{\dense}{P}
\newcommand{\student}{Q}
\newcommand{\weights}{\theta}
\newcommand{\mask}{m}

\newcommand{\expect}{\mathbb{E}}
\newcommand{\method}{\textsc{scout}\xspace}

\newcommand{\methodlong}{%
\underline{\textbf{\textsc{s}}}parse
\underline{\textbf{\textsc{c}}}onstrained
\underline{\textbf{\textsc{o}}}n-policy optimization
\underline{\textbf{\textsc{u}}}nder
\underline{\textbf{\textsc{t}}}rust regions}

\newtheorem{proposition}{Proposition}[section]
\newtheorem{theorem}[proposition]{Theorem}
\newtheorem{corollary}[proposition]{Corollary}
\newtheorem{assumption}[proposition]{Assumption}
\newtheorem{definition}[proposition]{Definition}
\newtheorem{lemma}[proposition]{Lemma}

\algrenewcommand\algorithmicrequire{\textbf{Require:}}
\algrenewcommand\algorithmicensure{\textbf{Output:}}
\algrenewcommand\algorithmiccomment[1]{\hfill// #1}

\title{Trust-Region On-Policy Sparse Optimization\\for Pruning Reasoning Language Models}

\author{Doyoon Kim$^{1}$ \quad Donghyun Oh$^{1}$ \quad Minjae Oh$^{2}$ \quad Yohan Jo$^{2}$ \quad Namhoon Lee$^{1,*}$ \\
$^{1}$POSTECH \quad $^{2}$Seoul National University \\
\texttt{\{doyoonkim,donghyun.oh,namhoon.lee\}@postech.ac.kr} \\
\texttt{\{kosair,yohan.jo\}@snu.ac.kr} \\
$^{*}$Corresponding author
}

\iclrfinalcopy
\begin{document}

\maketitle

\begin{abstract}
Reasoning language models incur high inference costs because they generate long chains of thought before producing an answer, making model compression techniques such as pruning increasingly important. 
However, current pruning approaches typically cause severe performance degradation at high sparsity, leaving effective reasoning model pruning an open problem.
In this work, we identify a key challenge in pruning reasoning models: pruning alters the prefixes---the prompts and partially generated sequences---encountered during generation, causing the fixed, off-policy calibration data to become increasingly mismatched with the evolving sparse model.
To tackle this challenge, we introduce \method, a novel sparse optimization framework that alleviates the distributional mismatch by leveraging on-policy data from the evolving sparse model, effectively curbing reasoning performance drop.
At its core, \method dynamically refines the sparsity mask through iterative pruning and reviving, while constraining each mask update within a KL divergence-based trust region to bound policy drift.
We further establish a stationarity bound for an idealized form of this alternating procedure, where the trust-region budget and rollout staleness govern the resulting convergence neighborhood.
Empirically, we show that SCOUT substantially outperforms existing pruning methods at high sparsity across Qwen3 models of varying scales.

\vspace{0.3em}
\noindent Code: \url{https://github.com/LOG-postech/scout}

\end{abstract}

\section{Introduction}
\label{sec:intro}

Recent large language models (LLMs) are increasingly being developed into reasoning models that generate long intermediate steps before producing a final answer, particularly for complex tasks such as mathematics and coding~\citep{guo2025deepseek,yang2025qwen3}.
While this paradigm has enabled a massive leap in solving complex reasoning tasks, it has concurrently triggered a sharp surge in inference expenses, as it routinely generates lengthy reasoning chains of tokens per query~\citep{muennighoff2025s1}.
This work attends to compressing reasoning models, particularly by network pruning~\citep{han2015learning}, which can offer an effective way to alleviate such inference overheads; by selectively removing a fraction of parameters, pruning minimizes both storage demands and memory access costs during generation, thereby alleviating the computational overhead of resource-intensive reasoning models~\citep{cheng2024survey}.

Despite its promise, pruning reasoning models remains in its infancy and poses unique challenges, particularly in preserving long-horizon reasoning fidelity at higher sparsity levels.
Recent efforts have primarily attempted to alleviate pruning damage by curating specialized calibration data; for instance, by leveraging reasoning trajectories generated by dense models \citep{lucas2026reasoning} or filtering them based on length and task difficulty \citep{xiang2025think}.
However, these approaches fundamentally rely on the static output distribution of unpruned models, overlooking the distribution shift induced as parameters are removed.
Pruning aligns the sparse model with the dense model only on these calibration data, yet during generation the sparse model conditions on its own outputs, which drift further from the calibration data as sparsity grows.
Errors on these unaligned contexts then compound over long generations~\citep{bengio2015scheduled,ranzato2016sequence}, posing a key obstacle to pruning reasoning models at high sparsity.

Based on this observation, we introduce \method (\methodlong), an on-policy pruning framework for reasoning models.
\method casts reasoning-model pruning as a constrained optimization problem that alternates between weight and mask updates, using trajectories generated by the current sparse model to guide pruning.
Because these on-policy signals are local to the model that generated them, large mask updates can make them less representative of the updated sparse model.
We therefore constrain each mask update with a KL-divergence trust region~\citep{schulman2015trpo} between consecutive sparse models, allowing the pruning mask to adapt gradually throughout optimization.

Empirically, across Qwen3-1.7B, 4B, and 8B on mathematical reasoning, code generation, and instruction following, \method achieves substantial gains over existing pruning methods, particularly at high sparsity.
Ablation studies reveal a strong interaction between the two components: on-policy information improves reasoning performance when mask updates are kept local by the trust region, whereas its benefit largely disappears without the trust region.
Theoretically, we show that the trust region bounds both the effect of each local update and the resulting shift in the distribution of generated trajectories. 
Under an idealized optimization setting, we further establish a stationarity bound governed jointly by the trust radius and the trajectory update frequency.
Together, these results indicate that reasoning-model pruning can be effectively approached as a principled on-policy optimization problem, where the pruning-induced distribution shift is explicitly controlled.

\section{Related Work}

\paragraph{LLM pruning.}
Post-training LLM pruning derives a sparse model from a dense one, optimizing to preserve the dense model's behavior on pre-collected calibration data.
Most methods adopt a surrogate objective that reconstructs the layer- or block-wise outputs
of the dense model on this data
\citep{frantar2023sparsegpt, sun2023wanda, meng2024alps, bai2024sparsellm, lee2025safe, shin2024rethinking},
while another line dispenses with such reconstruction and instead targets the model's own
output loss, increasing sparsity progressively
\citep{lee2026elsa, jang2026hidden}.
Across both lines, these methods have focused largely on settings involving little or no long-horizon generation, leaving pruning for long-form reasoning relatively underexplored despite its growing importance.

\paragraph{Reasoning model pruning.}
Reasoning-model pruning presents a different setting because reasoning models autoregressively generate long chains of thought (CoT).
As generation proceeds, each next-token prediction is conditioned on an increasingly long prefix produced by the model itself, making the inputs encountered at inference dependent on its own generations.
Recent work has therefore used model-generated reasoning traces for calibration.
\citet{ding2026rethinking} show that using CoT training data rather than a general-domain corpus better preserves reasoning performance;
RAC instead calibrates on reasoning traces generated by the dense model itself \citep{lucas2026reasoning}; and SSGR reports further gains from selecting these generations by difficulty and length~\citep{xiang2025think}. 
However, these methods rely on calibration data fixed before pruning and do not update it as pruning proceeds, so at high sparsity the prefixes encountered by the sparse model can drift away from the calibration data.

\paragraph{On-policy learning and trust regions.}
On-policy learning, where training data depends on the model itself, has become increasingly important for reasoning language models.
Methods such as GRPO learn from trajectories generated by the current model~\citep{shao2024deepseekmath}, while on-policy distillation (OPD) trains language models to match a teacher on student-generated trajectories~\citep{agarwal2024opd,gu2024minillm,lu2025onpolicydistillation}.
Because such supervision is tied to the current model's distribution, large updates can make it rapidly stale.
Trust-region methods limit this shift by constraining successive models to remain close~\citep{conn2000trust,nocedal2006numerical,schulman2015trpo}, and have recently been combined with OPD~\citep{xing2026tropd}.
These methods control continuous updates, whereas pruning introduces discrete mask transitions.
\method extends these ideas to sparse optimization by using trajectories from the evolving sparse model and constraining mask updates with a KL trust region.

\section{Method}
\label{sec:method}

Our primary goal is to prune a dense reasoning model while preserving its reasoning capabilities.
To this end, we formulate pruning as an iterative sparse optimization problem with a trust region, alternating between weight and mask updates (Section~\ref{sec:problem}).
For the weight update, we optimize the model under a fixed mask using on-policy and auxiliary objectives (Section~\ref{sec:weight-update}).
For the mask update, we rank coordinates by saliency, construct candidate masks along this ranking, and select the largest feasible change within the trust region (Section~\ref{sec:mask-update}).

\subsection{Problem Formulation and Approach}
\label{sec:problem}
We consider the problem of obtaining a sparse model $\student_{\theta, m}$---with weights $\weights \in \mathbb{R}^d$ and binary mask $\mask \in \{0,1\}^d$ yielding effective parameters $\theta \odot m$---by pruning a dense reasoning model $\dense$ while preserving reasoning quality.
Given a prompt $x$ drawn from a prompt distribution $\mathcal{D}_{\text{prompt}}$, we refer to an autoregressively generated sequence from a model as a rollout, and to any partial sequence encountered during that rollout as a prefix $h$.
Since reasoning models generate answers autoregressively, we align the two models by minimizing the KL divergence between their next-token distributions on prefixes generated by the sparse model $\student$.
Thus we formulate the pruning problem as:
\begin{equation}
\min_{\weights,\mask}\; \text{KL}_{\mu^{\student_{\weights,\mask}}}\big( \dense \,\|\, \student_{\weights,\mask} \big) \qquad 
\text{s.t.} \qquad \|\mask\|_0 \le K,
\label{eq:deployment-objective}
\end{equation}
where $\mu^{\student}$ denotes the distribution over prefixes induced by rollouts from model $\student$ on prompts $x \sim \mathcal{D}_{\text{prompt}}$, $K$ is the sparsity budget, and the prefix-averaged KL divergence is defined as
\begin{equation*}
\text{KL}_{\rho}(A \,\|\, B) := \expect_{x \sim \mathcal{D}_{\text{prompt}},\, h \sim \rho} \left[ \KL\left( A(\cdot \mid x,h) \,\middle\|\, B(\cdot \mid x,h) \right) \right],
\end{equation*}
evaluated for models $A$ and $B$ over a prefix distribution $\rho$.

\Cref{eq:deployment-objective} cannot be solved directly because evaluating the objective requires sampling from $\mu^{Q_{\theta, m}}$, which inherently depends on the parameters being optimized. 
A natural remedy is to fix the prefix distribution to that of the current model, optimize the model under that fixed distribution, and iteratively refresh the rollout distribution.
We instantiate this scheme over $T$ iterations, yielding a sequence of models $Q_0, Q_1, \dots, Q_T$ initialized at the dense model $Q_0 = P$ (with $m_0 = \mathbf{1}^d$) and terminating at a sparse model with $\Vert{}m_T\Vert{}_0 = K$.
At iteration $t$, replacing $\mu^{Q_{\theta, m}}$ with the prefix distribution $\mu^{Q_{t-1}}$ of the preceding model yields the surrogate objective $\text{KL}_{\mu^{Q_{t-1}}}(P \parallel Q_{\theta, m})$.

Because the surrogate fixes the prefix distribution at $\mu^{Q_{t-1}}$, it accurately approximates the true objective only when the updated sparse model produces prefixes similar to $Q_{t-1}$.
When this condition is violated, two failure modes emerge.
First, the update directions that minimize the surrogate are computed from information local to $Q_{t-1}$; a large update may move the model into a parameter region where these directions are no longer descent directions for the true objective. Second, while the surrogate is evaluated on prefixes from $Q_{t-1}$, the updated model will generate rollouts on its own prefixes at deployment. If the updated model deviates significantly from $Q_{t-1}$, the two prefix distributions diverge substantially—a mismatch that compounds with generation length and becomes particularly severe for reasoning models generating long chains of thought. 
Both failure modes can be mitigated by keeping each update close to $Q_{t-1}$ in output distribution (Appendix~\ref{sec:appendix-locality}).

We formalize this principle by constraining each iteration within a KL-divergence trust region of radius $\delta > 0$:
\begin{equation}
(\weights_t, \mask_t) \in \argmin_{\weights,\mask}\; \text{KL}_{\mu^{\student_{t-1}}}(\dense \| \student_{\weights,\mask}) \quad \text{s.t.} \quad \text{KL}_{\mu^{\student_{t-1}}}(\student_{t-1} \| \student_{\weights,\mask}) \le \delta, \;\; \|\mask\|_0 \le K_t,
\label{eq:local-constrained-problem}
\end{equation}
where $\student_t := \student_{\weights_t,\mask_t}$.
Here, each iteration removes as many weights as the trust region permits, and $K_t$ denotes the resulting number of active weights, which is at least $K$.

We solve \Cref{eq:local-constrained-problem} by alternating between weight and mask updates: each iteration $t$ collects rollouts from $\student_{t-1}$, performs $S_{\text{proj}}$ weight-update steps on the mask $\mask_{t-1}$ (\Cref{sec:weight-update}), and ends with a single mask update that produces $\mask_t$ (\Cref{sec:mask-update}). In this scheme, the trust-region constraint is enforced explicitly only at the mask update, with the weights held fixed (\Cref{eq:empirical-kl}); the weight updates in between are not screened, since each individual gradient step empirically changes the output distribution by far less than $\delta$ (\Cref{tab:app-weight-kl}).

\subsection{Weight update}
\label{sec:weight-update}

During the weight update, the mask is fixed at $\mask_{t-1}$, reducing \Cref{eq:local-constrained-problem} to an optimization problem over weights alone:
\begin{equation}
\min_{\weights}\;
\text{KL}_{\mu^{\student_{t-1}}}\big(\dense \| \student_{\weights,\mask_{t-1}}\big),
\label{eq:population-opd}
\end{equation}
assuming that each individual weight update step induces only a small distributional change (\Cref{tab:app-weight-kl}).
In practice, the expectation in \Cref{eq:population-opd} cannot be evaluated exactly.
We therefore approximate it via an on-policy distillation (OPD) objective using a finite cache $C_t$ of recent rollouts $(x,h)$ from the evolving sparse model, periodically refreshed every $S_{\mathrm{ref}}$ optimizer steps.
The objective is
\begin{equation}
\mathcal{L}_{\text{OPD},t}(\weights)
=
\frac{1}{|\mathcal{C}_t|}
\sum_{(x,h)\in\mathcal{C}_t}
\frac{1}{|h|}
\sum_{i=1}^{|h|}
\KL\left(
\dense(\cdot\mid x,h_{<i})
\,\middle\|\,
\student_{\weights,\mask_{t-1}}(\cdot\mid x,h_{<i})
\right).
\label{eq:empirical-opd}
\end{equation}

While this on-policy cache provides essential supervision on prefixes encountered by the sparse model, it represents only a finite sample and provides limited coverage.
To stabilize training and retain broad domain knowledge, we complement it with next-token prediction ($\mathcal{L}_{\text{NTP}}$) and knowledge distillation ($\mathcal{L}_{\text{KD}}$) evaluated over a fixed text corpus $\mathcal{D}_{\text{corpus}}$, whose prefixes are independent of model rollouts:
\begin{equation}
\mathcal{L}_{t}(\weights)
=
\mathcal{L}_{\text{NTP}}(\weights)
+
\lambda_{\text{KD}}\mathcal{L}_{\text{KD}}(\weights)
+
\lambda_{\text{OPD}}\mathcal{L}_{\text{OPD},t}(\weights).
\label{eq:recovery-objective}
\end{equation}
Here, $\mathcal{L}_{\text{OPD}, t}$ approximates the surrogate objective in \Cref{eq:population-opd}, while the corpus terms act as regularizers: $\mathcal{L}_{\text{KD}}$ aligns output distributions on standard text prefixes, and $\mathcal{L}_{\text{NTP}}$ provides ground-truth cross-entropy anchoring.

Within iteration $t$, we perform $S_{\text{proj}}$ projected Adam steps~\citep{kingma2014adam} on \Cref{eq:recovery-objective} initialized at $\weights_{t-1}$, sampling joint minibatches from $\mathcal{C}_t$ and $\mathcal{D}_{\text{corpus}}$.
After each gradient step, the mask $\mask_{t-1}$ is reapplied to ensure inactive weights remain zero.
Importantly, gradients and optimizer states are tracked across all coordinates prior to projection, allowing the subsequent mask update to leverage historical first- and second-moment statistics when reconsidering inactive weights (\Cref{sec:mask-update}).

\subsection{Mask Update}
\label{sec:mask-update}

\begin{figure}[t]
\centering
\tikzset{
  cellbase/.style={minimum size=0.34cm, inner sep=0pt, font=\tiny},
  act/.style={cellbase, draw=black!50, fill=black!6},
  off/.style={cellbase, draw=black, fill=black, text=white},
  prune/.style={cellbase, draw=orange!90!black, fill=orange!40, thick},
  revive/.style={cellbase, draw=green!55!black, fill=green!35, thick},
  arr/.style={-{Latex[length=1.8mm]}, thick, black!65},
  ttl/.style={anchor=south, align=center, font=\scriptsize\bfseries},
  sub/.style={anchor=north, align=center, font=\tiny, inner sep=1pt},
}
\def\s{0.34}
\newcommand{\grid}[3]{\foreach \r/\c/\v/\st in {#3}
  {\node[\st] at ({#1+(\c-1)*\s},{#2-(\r-1)*\s}) {\v};}}

\makebox[\linewidth][l]{\footnotesize(a) Before reaching target sparsity: $\|\mask_{t-1}\|_0>K$}
\vspace{1pt}
\resizebox{\linewidth}{!}{%
\begin{tikzpicture}[font=\scriptsize]
\path (-1.15,0.95) rectangle (14.05,-2.05);

\grid{0}{0}{1/1/16/act,1/2/4/act,1/3/13/act,1/4/1/act,
            2/1/11/act,2/2/5/act,2/3/2/off,2/4/3/act,
            3/1/14/off,3/2/6/act,3/3/12/act,3/4/7/act,
            4/1/10/off,4/2/8/act,4/3/15/act,4/4/9/act}
\node[ttl] at (0.51,0.3) {(i) Weight update};
\node[sub] at (0.51,-1.25)
  {Post-update: $\|\mask_{t-1}\|_0=13$\\ cells show saliency $s_t$\\[1pt]
   \tikz\node[act,minimum size=0.16cm]{};~active\quad
   \tikz\node[off,minimum size=0.16cm]{};~inactive};

\draw[arr] (1.35,-0.51) -- (2.35,-0.51) node[midway,above]{TopK};

\grid{2.7}{0}{1/1/16/act,1/2/4/prune,1/3/13/act,1/4/1/prune,
              2/1/11/act,2/2/5/prune,2/3/2/off,2/4/3/prune,
              3/1/14/revive,3/2/6/prune,3/3/12/act,3/4/7/prune,
              4/1/10/revive,4/2/8/prune,4/3/15/act,4/4/9/act}
\node[ttl] at (3.21,0.3) {(ii) Target $\mask_t^\star$, $K{=}8$};
\node[sub] at (3.21,-1.25)
  {\tikz\node[prune,minimum size=0.16cm]{};~$\mathcal P_t$, $|\mathcal P_t|{=}7$\\[1pt]
   \tikz\node[revive,minimum size=0.16cm]{};~$\mathcal R_t$, $|\mathcal R_t|{=}2$};

\draw[arr] (4.05,-0.51) -- (5.05,-0.51) node[midway,above]{Eq.~(\ref*{eq:projection-path})};

\node at (5.45,-0.51) {$\cdots$};
\grid{5.85}{0}{1/1//act,1/2//off,1/3//act,1/4//off,
               2/1//act,2/2//act,2/3//off,2/4//off,
               3/1//revive,3/2//act,3/3//act,3/4//act,
               4/1//revive,4/2//act,4/3//act,4/4//act}
\node[sub] at (6.36,-1.25) {$k{=}3$\\ 3 prunes, 2 revives\\ $\|\mask_t^{(3)}\|_0{=}12$};
\node at (7.55,-0.51) {$\cdots$};
\grid{8.25}{0}{1/1//act,1/2//off,1/3//act,1/4//off,
              2/1//act,2/2//off,2/3//off,2/4//off,
              3/1//revive,3/2//off,3/3//act,3/4//off,
              4/1//revive,4/2//off,4/3//act,4/4//act}
\node[sub] at (8.76,-1.25) {$k{=}|\mathcal P_t|{=}7$\\ 7 prunes, 2 revives\\ $\|\mask_t^{(7)}\|_0{=}K$};
\node[ttl] at (7.55,0.3) {(iii) Mask candidates $\mask_t^{(k)}$\\[-1pt] {\normalfont\tiny $k$ prunes, $\min(k,|\mathcal R_t|)$ revives}};

\draw[arr] (9.6,-0.51) -- (10.6,-0.51) node[midway,above]{Eq.~(\ref*{eq:accepted-k})};

\begin{scope}[shift={(11.05,-1.05)}]
\def\bw{0.24}\def\dx{0.30}\def\hs{0.5}
\draw[arr] (-0.12,0) -- ({8*\dx+0.1},0) node[right]{$k$};
\draw[arr] (-0.12,0) -- (-0.12,1.3) node[left,inner sep=1pt]{$\widehat D_t(k)$};
\draw[dashed, red!75!black] (-0.12,\hs) -- ({8*\dx+0.05},\hs) node[right,red!75!black]{$\delta$};
\foreach \k/\v/\col in {0/0/blue!65,1/0.2/blue!65,2/0.35/blue!65,3/0.6/blue!65,
                        4/1.3/black!25,5/1.1/black!25,6/1.7/black!25,7/2.4/black!25}
  {\fill[\col] ({\k*\dx},0) rectangle ({\k*\dx+\bw},{\v*\hs});
   \node[below,inner sep=1pt] at ({\k*\dx+\bw/2},0) {\k};}
\node[above,blue!60!black,inner sep=1pt] at ({3*\dx+\bw/2},{0.6*\hs}) {$k_t^\star$};
\node[ttl] at ({4*\dx},1.35) {(iv) KL trust region};
\node[sub] at ({4*\dx},-0.2) {$k_t^\star{=}\max\{k:\widehat D_t(k)\le\delta\}{=}3$\\ $\mask_t=\mask_t^{(3)}$};
\end{scope}
\end{tikzpicture}}

\vspace{6pt}

\makebox[\linewidth][l]{\footnotesize(b) After reaching target sparsity: $\|\mask_{t-1}\|_0=K$}
\vspace{1pt}
\resizebox{\linewidth}{!}{%
\begin{tikzpicture}[font=\scriptsize]
\path (-1.15,0.95) rectangle (14.05,-2.05);

\grid{0}{0}{1/1/3/act,1/2/14/off,1/3/6/act,1/4/9/off,
            2/1/11/off,2/2/16/act,2/3/15/off,2/4/1/act,
            3/1/7/act,3/2/8/off,3/3/12/off,3/4/4/act,
            4/1/10/off,4/2/2/act,4/3/5/act,4/4/13/off}
\node[ttl] at (0.51,0.3) {(i) Weight update};
\node[sub] at (0.51,-1.25)
  {Post-update: $\|\mask_{t-1}\|_0=8$\\ cells show saliency $s_t$\\[1pt]
   \tikz\node[act,minimum size=0.16cm]{};~active\quad
   \tikz\node[off,minimum size=0.16cm]{};~inactive};

\draw[arr] (1.35,-0.51) -- (2.35,-0.51) node[midway,above]{TopK};

\grid{2.7}{0}{1/1/3/prune,1/2/14/revive,1/3/6/prune,1/4/9/revive,
              2/1/11/revive,2/2/16/act,2/3/15/revive,2/4/1/prune,
              3/1/7/prune,3/2/8/off,3/3/12/revive,3/4/4/prune,
              4/1/10/revive,4/2/2/prune,4/3/5/prune,4/4/13/revive}
\node[ttl] at (3.21,0.3) {(ii) Target $\mask_t^\star$, $K{=}8$};
\node[sub] at (3.21,-1.25)
  {\tikz\node[prune,minimum size=0.16cm]{};~$\mathcal P_t$, $|\mathcal P_t|{=}7$\\[1pt]
   \tikz\node[revive,minimum size=0.16cm]{};~$\mathcal R_t$, $|\mathcal R_t|{=}7$};

\draw[arr] (4.05,-0.51) -- (5.05,-0.51) node[midway,above]{Eq.~(\ref*{eq:projection-path})};

\node at (5.45,-0.51) {$\cdots$};
\grid{5.85}{0}{1/1//off,1/2//revive,1/3//act,1/4//off,
               2/1//off,2/2//act,2/3//revive,2/4//off,
               3/1//act,3/2//off,3/3//revive,3/4//off,
               4/1//off,4/2//off,4/3//act,4/4//revive}
\node[sub] at (6.36,-1.25) {$k{=}4$\\ 4 swaps\\ $\|\mask_t^{(4)}\|_0{=}8$};
\node at (7.55,-0.51) {$\cdots$};
\grid{8.25}{0}{1/1//off,1/2//revive,1/3//off,1/4//revive,
              2/1//revive,2/2//act,2/3//revive,2/4//off,
              3/1//off,3/2//off,3/3//revive,3/4//off,
              4/1//revive,4/2//off,4/3//off,4/4//revive}
\node[sub] at (8.76,-1.25) {$k{=}|\mathcal P_t|{=}7$\\ 7 swaps\\ $\mask_t^{(7)}=\mask_t^\star$};
\node[ttl] at (7.55,0.3) {(iii) Mask candidates $\mask_t^{(k)}$\\[-1pt] {\normalfont\tiny $k$ prunes, $k$ revives}};

\draw[arr] (9.6,-0.51) -- (10.6,-0.51) node[midway,above]{Eq.~(\ref*{eq:accepted-k})};

\begin{scope}[shift={(11.05,-1.05)}]
\def\bw{0.24}\def\dx{0.30}\def\hs{0.5}
\draw[arr] (-0.12,0) -- ({8*\dx+0.1},0) node[right]{$k$};
\draw[arr] (-0.12,0) -- (-0.12,1.3) node[left,inner sep=1pt]{$\widehat D_t(k)$};
\draw[dashed, red!75!black] (-0.12,\hs) -- ({8*\dx+0.05},\hs) node[right,red!75!black]{$\delta$};
\foreach \k/\v/\col in {0/0/blue!65,1/0.15/blue!65,2/0.3/blue!65,3/0.7/blue!65,4/0.9/blue!65,
                        5/1.6/black!25,6/1.3/black!25,7/2.1/black!25}
  {\fill[\col] ({\k*\dx},0) rectangle ({\k*\dx+\bw},{\v*\hs});
   \node[below,inner sep=1pt] at ({\k*\dx+\bw/2},0) {\k};}
\node[above,blue!60!black,inner sep=1pt] at ({4*\dx+\bw/2},{0.9*\hs}) {$k_t$};
\node[ttl] at ({4*\dx},1.35) {(iv) KL trust region};
\node[sub] at ({4*\dx},-0.2) {$k_t{=}\max\{k:\widehat D_t(k)\le\delta\}{=}4$\\ $\mask_t=\mask_t^{(4)}$};
\end{scope}
\end{tikzpicture}}

\caption{
One \method mask update on a toy $4 \times 4$ parameter block.
(a) Before reaching the target sparsity, the path combines revivals with net pruning, progressively decreasing the number of active weights.
(b) Once the target sparsity is reached, prune and revive candidates are paired one-to-one, allowing the same mechanism to perform support swaps at fixed sparsity.
In both cases, the target support $m_t^\star$ is dynamically recomputed at later projection events as the weights and saliency evolve.
}
\label{fig:scout_overview}
\end{figure}
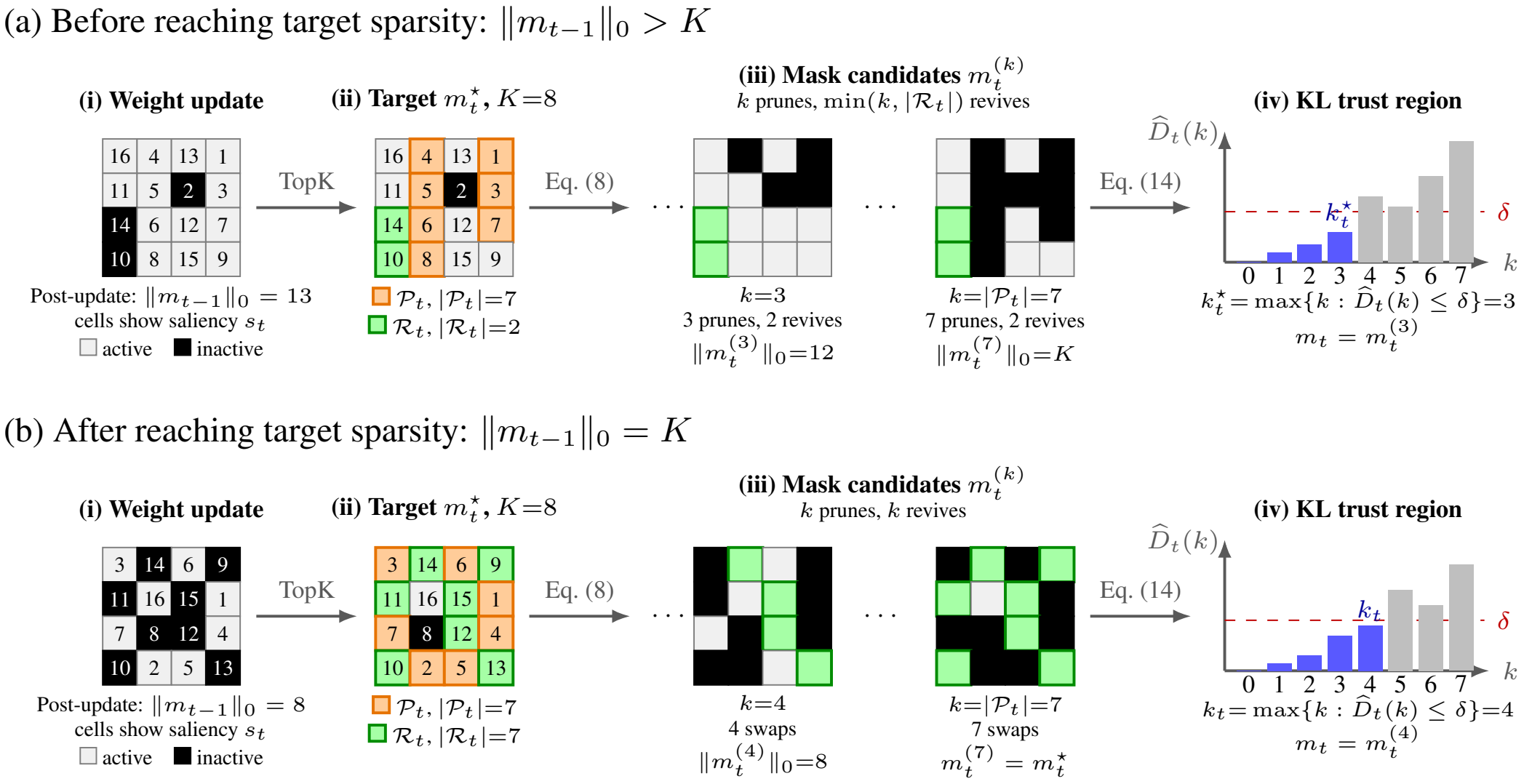
A mask update proceeds in two steps: first, coordinates are ordered by a saliency measure derived from Adam optimizer statistics, and then the mask is updated along this ordering as far as the trust region permits---either reducing active weights toward the target sparsity or, once the target is reached, replacing low-saliency weights with higher-saliency ones (\Cref{fig:scout_overview}).
We adopt this two-step procedure because directly optimizing \Cref{eq:local-constrained-problem} over binary masks $m$ is computationally intractable.

Let $\widetilde{\weights}_t$ denote the weights produced by the last Adam step of iteration $t$ before the mask is applied.
Because Adam states are tracked across all coordinates, including inactive ones, both the updated weight $\widetilde{\weights}_{t,i}$ and the second-moment estimate $v_{t,i}$ are available for every coordinate $i$.
We define the coordinate-wise saliency score as:
\begin{equation}
    s_{t,i} = |\widetilde{\weights}_{t,i}|\sqrt{v_{t,i}}.
\end{equation}

This score combines the weight magnitude with a running estimate of its gradient scale: a coordinate is deemed salient when it is both large and has sustained substantial gradients during recovery.
While this saliency metric has been explored in neural network pruning \citep{jang2026hidden}, we provide further theoretical justification tailored to our objective in \Cref{eq:local-constrained-problem} at the end of this section.

The saliency ranking identifies a target support $m_t^\star$ comprising the $K$ highest-scoring coordinates.
Transitioning directly to $m_t^\star$, however, may violate the trust region condition.
We therefore interpolate a sequence of candidate masks between $m_{t-1}$ and $m_t^\star$, and use the trust region constraint to decide how far to move.
Identifying binary masks with their support sets, define the prune and revive sets:
\begin{equation}
    \mathcal{P}_t = \mask_{t-1} \setminus \mask_t^\star, \qquad \mathcal{R}_t = \mask_t^\star \setminus \mask_{t-1},
\end{equation}
ordered by increasing and decreasing saliency, respectively.
Denoting their leading $k$ elements by $\mathcal{P}_t^{[k]}$ and $\mathcal{R}_t^{[k]}$, we construct a family of candidate masks indexed by $k$:
\begin{equation}
\mask_t^{(k)} = \big(\mask_{t-1} \setminus \mathcal{P}_t^{[k]}\big) \cup \mathcal{R}_t^{[\min(k,|\mathcal{R}_t|)]}, \qquad 0 \le k \le |\mathcal{P}_t|.
\label{eq:projection-path}
\end{equation}
At $k = 0$ the candidate is the current mask; at $k = |\mathcal{P}_t|$ it is the target $m_t^\star$.
Each intermediate candidate removes the $k$ lowest-saliency active coordinates and adds the highest-saliency inactive ones.
The resulting sequence defines a saliency-ordered path from the current mask toward $m_t^\star$, progressively removing lower-saliency active coordinates and reviving higher-saliency inactive ones.

Before the target sparsity is reached, $|\mathcal{P}_t| > |\mathcal{R}_t|$, so moving far enough along the sequence produces net pruning. 
Once the target is reached, $|\mathcal{P}_t| = |\mathcal{R}_t|$ and the sequence consists only of swaps at fixed sparsity.
In both regimes, previously pruned weights can be revived, because the saliency scores shift as the weights and rollout cache are updated across iterations: 
a coordinate that was unimportant at an earlier iteration may become important later.

We select the final mask by evaluating the empirical trust-region constraint on the rollout cache $\mathcal{C}_t$ over candidate masks, using an efficient candidate search described in Appendix~\ref{app:algorithm}.
Among the evaluated candidates, we accept the largest $k$ satisfying the constraint, set $m_t = m_t^{(k)}$, and project the weights as $\theta_t = \widetilde{\theta}_t \odot m_t$.
Thus, the saliency ranking determines the proposed mask-transition path, while the trust-region screen controls how far the mask moves along this path.

\paragraph{Justification of saliency score.}

We provide an intuitive justification connecting the saliency score to the mask-update objective.
A first-order Taylor expansion of the surrogate objective in \Cref{eq:local-constrained-problem} around the unmasked weights $\widetilde{\theta}_t$ (i.e., $Q_{\widetilde{\theta}_t} := Q_{\widetilde{\theta}_t, \mathbf{1}}$) reveals that the perturbation induced by applying a mask $m$ is governed by the inner product between the objective gradient and the zeroed parameters:
\begin{equation}
\text{KL}_{\mu^{Q_{t-1}}} (P \parallel Q_{\widetilde{\theta}_t, m}) - \text{KL}_{\mu^{Q_{t-1}}} (P \parallel Q_{\widetilde{\theta}_t}) \approx - \left\langle \nabla \text{KL}_{\mu^{Q_{t-1}}} (P \parallel Q_{\widetilde{\theta}_t}), \, \widetilde{\theta}_t \odot (\mathbf{1} - m) \right\rangle.
\label{eq:first-order-change}
\end{equation}
Although this first-order linearization loosens when pruning a substantial fraction of weights, it suggests ranking coordinates by their individual contributions to this perturbation.
Taking the absolute value and applying the triangle inequality bounds the objective change by $\sum_{i: m_i = 0} \vert{}[\nabla \text{KL}_{\mu^{Q_{t-1}}} (P \parallel Q_{\widetilde{\theta}_t})]_i\vert{} \vert{}\widetilde{\theta}_{t, i}\vert{}$.
Because the exact population gradient in \Cref{eq:first-order-change} is inaccessible, we utilize the stochastic gradients of the full training objective in \Cref{eq:recovery-objective} tracked during the weight update.
We can treat Adam's second-moment estimate $v_{t,i}$, which tracks an exponential moving average of squared stochastic gradients for each coordinate, as a proxy for the squared gradient magnitude of coordinate $i$.
Consequently, using the Jensen's inequality $\vert{}\mathbb{E}[g]\vert{} \le \sqrt{\mathbb{E}[g^2]}$, the degradation caused by the mask is approximately bounded by:
\begin{equation}
    \left\vert{} \text{KL}_{\mu^{Q_{t-1}}} (P \parallel Q_{\widetilde{\theta}_t, m}) - \text{KL}_{\mu^{Q_{t-1}}} (P \parallel Q_{\widetilde{\theta}_t}) \right\vert{} \lesssim \sum_{i: m_i = 0} s_{t, i}, \qquad \text{where } s_{t, i} = \vert{}\widetilde{\theta}_{t, i}\vert{} \sqrt{v_{t, i}}.
    \label{eq:saliency-score}
\end{equation}
Under this bound, each $s_{t, i}$ quantifies the worst-case cost of zeroing coordinate $i$.
Minimizing this upper bound under a sparsity budget of $\Vert{}m\Vert{}_0 = K$ requires zeroing the coordinates with the smallest saliency scores, which is mathematically equivalent to retaining the $K$ highest-scoring coordinates—directly yielding the target support $m_t^\star$.
We provide a more comprehensive theoretical analysis in Appendix~\ref{sec:appendix-saliency}.

\section{Optimization Analysis}
\label{sec:convergence}
In this section, we give convergence bounds for the \method method using tools from classical optimization theory.
However, analyzing the method involves two complications: the surrogate it optimizes changes when rollout cache is updated (every $S_\text{ref}$ steps), and the mask update stage changes the mask (every $S_\text{proj}$ steps).
We show that \method reaches the neighborhood of the stationary point of the surrogate objective.
The full analysis including formal statement of assumptions and proofs is presented at Appendix~\ref{appendix:convergence-analysis}.

We first introduce notations and concept for theoretical analysis.
Instead of treating two optimization variables $\theta, m$ separately, we consider $w := \theta \odot m$ in our analysis.
Especially, we use $\tilde w_{t+1} := \tilde\theta_{t+1} \odot m_t$  and $w_{t+1} = \tilde\theta_{t+1} \odot m_{t+1}$ for analyzing each update step.
Also, for analysis, we work with the objective $\mathcal{L}_{\mathrm{OPD}, t}$ instead of $\mathcal{L}_t$ in \Cref{eq:recovery-objective}.
Following convention in optimization theory, in this section, we assume there is one optimizer update from step $t$ to $t+1$, contrary to \Cref{sec:method} where multiple updates occurred between step $t$ and $t+1$.
As we solve a sparsity-constrained optimization problem, we use the concept of support-stationary point \citep{beck2013sparsity}.
For a support $S \subseteq \{1,\ldots,d\}$ with $|S| \le K$ and objective $\mathcal{L}$, we say $w$ with $\operatorname{supp}(w)\subseteq S$ is support-stationary for $\mathcal{L}$ on $S$ if $\nabla_S \mathcal{L}(w) := \nabla \mathcal{L}(w) \odot \mathbf{1}_S = 0$, where $\mathbf{1}_S \in \{0,1\}^d$ is the indicator of $S$.
For our analysis, we measure convergence progress by $g_t := \nabla_{S_t} \mathcal{L}_t (w_t)$, where $S_t := \{i : m_{t,i}=1\}$ is the active support at step $t$, with $|S_t| \le K_t$.

\begin{theorem}[Stationarity of \method, informal]
    Suppose that on the region visited by the iterates, (i) $\mathcal{L}_{\mathrm{OPD},t}$ is $L$-smooth, (ii) every supervision target $T(\cdot | h)$ at $\mathcal{L}_{\mathrm{OPD},t}$ satisfies $T(\cdot | h) \leq R Q_t(\cdot | h)$ for some $R>0$ and prefix $h$, and (iii) weight update is done by gradient descent with learning rate $\eta \leq 1/L$.
    Also, let $\bar{\xi}$ bound $\xi_t := \mathcal{L}_{t+1}(w_{t+1})- \mathcal{L}_t(w_{t+1})$ at any rollout cache update.
    Then with $\psi (\delta) := R (\delta + \sqrt{\delta/2})$, for every $T \geq 1$, the following convergence bound holds:
    \begin{equation}\label{eq:convergence_timevarying_objective}
        \frac{1}{T} \sum_{t=0}^{T-1} \| g_t \|^2 \leq \frac{2 \mathcal{L}_0 (w_0)}{\eta T} + \frac{2\psi(\delta)}{\eta S_{\mathrm{proj}}} + \frac{2 \bar{\xi}}{\eta S_{\mathrm{ref}}}.
    \end{equation}
\end{theorem}
\begin{proof}[Proof Sketch]
    One iteration changes the surrogate by
    \begin{equation}\label{eq:decomp}
        \mathcal{L}_{t+1}(w_{t+1}) - \mathcal{L}_t(w_t)  = \underbrace{\mathcal{L}_t(\tilde w_{t+1}) - \mathcal{L}_t(w_t)}_{\text{weight update}}   + \underbrace{\mathcal{L}_t (w_{t+1}) - \mathcal{L}_t(\tilde w_{t+1})}_{\Delta_t:\ \text{mask update}}  + \underbrace{\mathcal{L}_{t+1}(w_{t+1}) - \mathcal{L}_t (w_{t+1})}_{\xi_t:\ \text{rollout cache update}}.
    \end{equation}
    The weight update term is bounded above by a negative quantity $- \frac{\eta}{2} \|g_t\|^2$, using descent lemma from classical optimization theory.
    The mask update term can be bounded by a trust region condition and Pinsker's inequality between the models immediately before and after the mask update, which share the same weights.
    The third term is derived by the assumption and the fact that rollout cache is updated every $S_{\mathrm{ref}}$ steps.
    Taking the sum over $t=0$ to $T-1$ of \Cref{eq:decomp} gives the bound for $\frac{1}{T} \sum_{t=0}^{T-1} \| g_t \|^2$.
\end{proof}

In the right hand side of \Cref{eq:convergence_timevarying_objective}, the first term is the usual $O(1/T)$ optimization error.
The second and third term are error terms induced by staleness in mask and rollout cache, respectively.
Note that we can control the second term by changing $\delta$ since $\psi(\delta) \to 0$ as $\delta \to 0$.
\method thus approaches support stationarity of the surrogate up to a floor set by the trust region constraint and rollout cache staleness.

\section{Experiments}
\label{sec:experiments}

\begin{figure}[t]
\centering
\includegraphics[width=\textwidth]{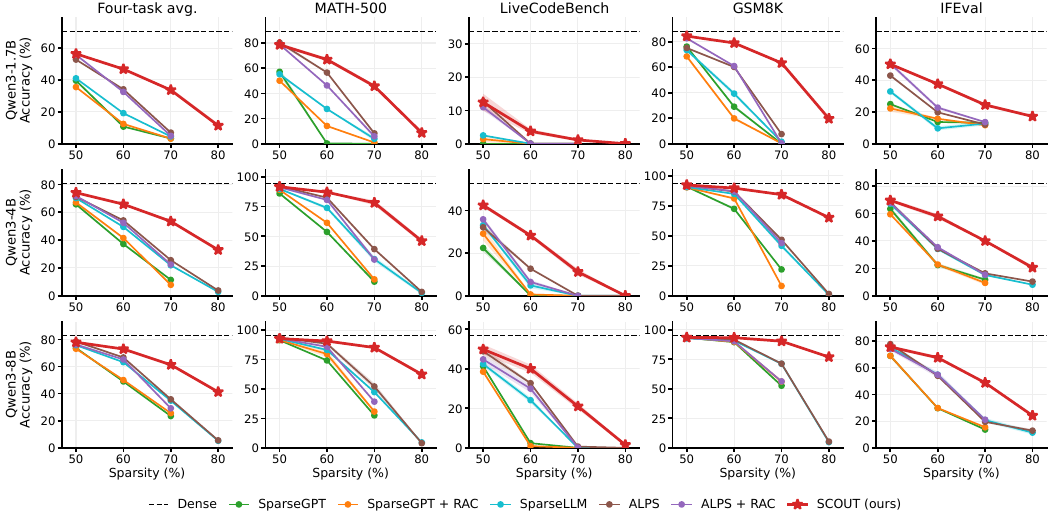}
\caption{Accuracy versus unstructured sparsity on Qwen3-1.7B, 4B, and 8B (rows), per task and averaged. 
Baseline performance deteriorates sharply beyond 60\%, while \method retains substantially stronger performance at high sparsity.
Task-wise numbers in Appendix~\ref{sec:appendix-full-results}.}
\label{fig:sweep}
\end{figure}

We first evaluate \method across model scales and sparsity levels (Section~\ref{sec:exp-main}), then examine whether the performance degradation caused by a baseline can be recovered through additional post-pruning training (Section~\ref{sec:exp-analysis}), analyze the individual and joint effects of the trust region and on-policy terms (Section~\ref{sec:exp-ablation}), and evaluate whether the resulting sparsity translates into wall-clock decoding acceleration (Section~\ref{sec:exp-acceleration}).

\subsection{Setup}
\label{sec:exp-setup}

We evaluate pruned Qwen3-1.7B, 4B, and 8B~\citep{yang2025qwen3} in thinking mode on MATH-500~\citep{lightman2024verify} and GSM8K~\citep{cobbe2021training} for mathematical reasoning, LiveCodeBench~\citep{jain2025livecodebench} for code generation, and IFEval~\citep{zhou2023ifeval} for instruction following.
We consider 50--80\% sparsity, a challenging regime where prior work already reports substantial performance degradation at 50\% sparsity~\citep{lucas2026reasoning,xiang2025think}.
Baselines include SparseGPT~\citep{frantar2023sparsegpt}, a standard reconstruction-based method, and SparseLLM~\citep{bai2024sparsellm} and ALPS~\citep{meng2024alps}, two recent pruning methods shown to perform well at high sparsity.
Following RAC~\citep{lucas2026reasoning}, we also evaluate SparseGPT and ALPS using calibration data in which dense-model generations replace OpenThoughts3 reasoning responses on the same prompts (``+RAC'').
We report averages over three evaluation seeds, scoring mathematical tasks by correctness of the extracted final answer, LiveCodeBench by whether the generated code passes the tests, and IFEval by whether the response satisfies the specified instructions.
For each task, we set the maximum generation length to rarely truncate dense-model responses.
The fixed corpus consists of 80\% OpenThoughts3 reasoning responses~\citep{guha2026openthoughts} and 20\% FineWeb text~\citep{penedo2024fineweb}; the one-shot baselines are also calibrated on this corpus rather than on the standard C4~\citep{raffel2019t5}.
Full details are provided in Appendix~\ref{app:setup}.

\subsection{Performance across sparsity levels}
\label{sec:exp-main}

As shown in Figure~\ref{fig:sweep}, \method achieves the strongest overall performance, and its advantage becomes particularly pronounced as sparsity increases.
At 50--60\% sparsity, the baselines remain relatively competitive, whereas at 70\% and above, their performance deteriorates sharply.
For example, on Qwen3-4B, ALPS's four-task average accuracy drops from 54.1\% at 60\% sparsity to 25.6\% at 70\%, while \method retains 65.8\% and 53.4\%, respectively.
We observe the same high-sparsity advantage consistently across Qwen3-1.7B, 4B, and 8B, and across all four evaluated tasks.
Among the baselines, performance generally improves from SparseGPT to SparseLLM to ALPS, with ALPS providing the strongest baseline across sparsity levels and model scales.

We further examine the effect of RAC-style calibration by replacing the OpenThoughts3 responses with generations from the dense model.
For SparseGPT, this change improves the four-task average by 4.3 percentage points at 60\% sparsity, but the effect reverses at 70\%, where performance drops by 3.6 points.
For the stronger ALPS baseline, the benefit is more limited: using dense-model generations yields little improvement and can instead hurt performance, including a 6.6-point drop in four-task average on Qwen3-8B at 70\% sparsity.

Overall, generations from the dense model can improve pruning in some lower-sparsity settings, but this benefit becomes limited as sparsity increases.
This trend is consistent with our motivation: as pruning changes the sparse model more substantially, the prefixes encountered during its own generation can increasingly differ from those represented by data collected from the dense model before pruning.
\method instead incorporates generations from the evolving sparse model throughout pruning, while constraining each mask update with a trust region.

Beyond accuracy, \method generally produces shorter responses than the pruning baselines, particularly at higher sparsity; for example, on MATH-500 with Qwen3-4B at 60\% sparsity, the average generation length is 5.1K tokens for \method compared with 6.9K for ALPS.
At the same time, generation length tends to increase with sparsity, consistent with observations in prior work~\citep{lucas2026reasoning,xiang2025think}; on the same model and task, \method's average generation length increases from 3.9K tokens for the dense model to 5.1K at 60\% sparsity and 7.2K at 70\%.
This is practically important because longer generations directly increase decoding cost and can offset part of the speedup from sparsity (Appendix~\ref{sec:appendix-cost}).

\subsection{Post-pruning training narrows but does not close the gap}
\label{sec:exp-analysis}

\begin{wrapfigure}{r}{0.50\textwidth}
\vspace{-8pt}
\centering
\includegraphics[width=\linewidth]{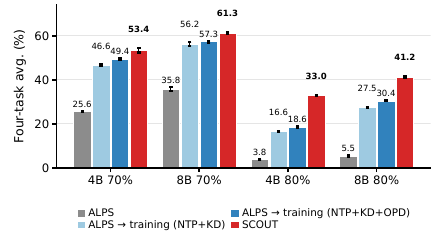}
\vspace{-5pt}
\caption{ALPS mask trained with subsets of \method's objective, vs.\ \method.}
\label{fig:exp}
\vspace{-6pt}
\end{wrapfigure}

Training a baseline model with a fixed mask largely closes the gap with \method at moderate sparsity, but becomes insufficient as sparsity increases.
Since ALPS provides the strongest one-shot baseline, we train its remaining weights while keeping the mask fixed for the same number of optimization steps and fixed-corpus token budget as \method, using either NTP+KD or the full NTP+KD+OPD weight-update objective in~\Cref{eq:recovery-objective}.
As shown in Figure~\ref{fig:exp}, training substantially improves ALPS, yet \method remains stronger at 70--80\% sparsity on Qwen3-4B and 8B.
For example, at 70\% sparsity on Qwen3-4B, ALPS improves from 25.6 to 46.6 with NTP+KD and to 49.4 with NTP+KD+OPD, while \method reaches 53.4.
On Qwen3-8B, \method matches the strongest baseline at 50\% sparsity and its advantage grows with sparsity, reaching 1.7, 4.0, and 10.8 points at 60\%, 70\%, and 80\%, respectively (Appendix~\ref{sec:appendix-full-results}).

\begin{figure}[t]
\centering

\begin{subfigure}[t]{0.305\textwidth}
\vspace{0pt}
\centering
\includegraphics[
    width=\linewidth,
    height=1.75in,
    keepaspectratio,
    trim=6pt 0 0 0,
    clip
]{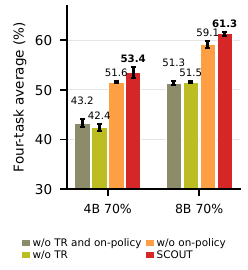}
\caption{TR--on-policy interaction}
\label{fig:abl-a}
\end{subfigure}
\hfill
\begin{subfigure}[t]{0.335\textwidth}
\vspace{0pt}
\centering
\includegraphics[
    width=\linewidth,
    height=1.75in,
    keepaspectratio,
    trim=0 0 0 0,
    clip
]{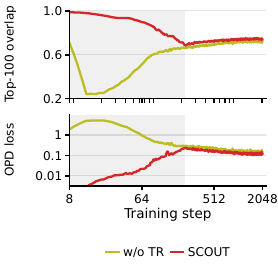}
\caption{Top-100 overlap and OPD loss}
\label{fig:abl-b}
\end{subfigure}
\hfill
\begin{subfigure}[t]{0.335\textwidth}
\vspace{0pt}
\centering
\includegraphics[
    width=\linewidth,
    height=1.75in,
    keepaspectratio,
    trim=7pt 0 0 0,
    clip
]{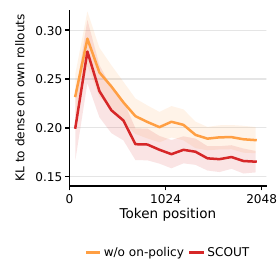}
\caption{KL on own rollouts}
\label{fig:abl-c}
\end{subfigure}

\caption{
Analysis of the trust region and on-policy information at 70\% sparsity.
(a) Four-task average with the trust region and/or on-policy information removed on Qwen3-4B and 8B.
(b) Top-100 overlap between the sparse and dense models' next-token predictions and the OPD loss on the sparse model's own rollouts during pruning; shaded region indicates the mask-growth phase.
(c) Per-token KL divergence from the dense model on the sparse model's own rollouts over held-out prompts.
Details for (b) are provided in Appendix~\ref{sec:appendix-opkl-training} and for (c) in Appendix~\ref{sec:appendix-klgap}.
}

\label{fig:abl}
\end{figure}

\subsection{Interaction between the trust region and on-policy information}
\label{sec:exp-ablation}

We next examine how the trust region and on-policy information work together in \method.
Our key finding is that on-policy information is beneficial when successive mask updates are kept local by the trust region, whereas its benefit largely disappears when the model changes too abruptly.
Figure~\ref{fig:abl} examines this interaction from performance and rollout dynamics.

Figure~\ref{fig:abl-a} first shows this interaction at the level of downstream performance.
With the trust region, on-policy information consistently improves performance on both Qwen3-4B and 8B.
Without the trust region, however, its benefit largely disappears and can even reverse: the four-task average remains essentially unchanged on Qwen3-8B (51.3 to 51.5) and decreases on Qwen3-4B (43.2 to 42.4).

Figure~\ref{fig:abl-b} helps explain this behavior.
We track the overlap between the top-100 vocabulary tokens under the sparse and dense next-token distributions, where higher overlap means that the two models favor more of the same next-token candidates~\citep{li2026rethinking}, together with the OPD loss on the sparse model's own rollouts, where lower loss indicates a closer match to the dense model.
Without the trust region, the first projection sharply reduces this overlap and spikes the OPD loss, and this degradation persists throughout training.
\method instead maintains higher overlap and lower OPD loss by changing the mask more gradually, indicating that the abrupt initial transition is not fully recovered by subsequent optimization.

With mask updates kept local by the trust region, on-policy information reduces mismatch along the sparse model's own generation trajectory.
As shown in Figure~\ref{fig:abl-c}, removing it consistently increases the KL to the dense model on prefixes generated by the sparse model itself, while the two models remain nearly indistinguishable on fixed OpenThoughts3 text (Appendix~\ref{sec:appendix-klgap}).
Together, these results show complementary roles: the trust region limits mask-induced shifts, while on-policy information specifically reduces distributional drift on the prefixes encountered by the sparse model.

\subsection{Decoding acceleration}
\label{sec:exp-acceleration}

The practical benefit of high sparsity depends on whether the obtained sparse representation translates into reduced per-token cost and faster decoding at the sequence level, particularly for reasoning models whose generations can become longer after pruning.
We therefore benchmark single-stream decoding of \method-pruned Qwen3-8B models with the MACKO sparse kernel~\citep{macko2026macko} and combine the measured per-token latency with the observed generation length on each benchmark (Appendix~\ref{sec:appendix-latency}).
At 60\% sparsity, \method preserves over 95\% of the dense-model performance on both MATH-500 and GSM8K while achieving approximately 1.44$\times$ per-token decoding speedup.
Even after accounting for the longer generations of the sparse model, this corresponds to approximately 1.3$\times$ effective decoding speedup on both benchmarks.
At higher sparsity, per-token decoding becomes faster still, but the accompanying increase in generation length increasingly offsets this gain.
Overall, these results show that the sparsity produced by \method can translate into practical decoding acceleration.

\section{Discussion and Future Work}

We introduced \method, which uses on-policy information from the evolving sparse model and a KL trust region to guide iterative sparse optimization.
Across Qwen3 models, \method enables substantially stronger reasoning performance than existing prior art while also yielding practical decoding acceleration.
However, performance still degrades as sparsity increases, particularly on more challenging tasks, while pruning also tends to lengthen generations, partially offsetting the acceleration from sparse execution.
Whether this increase in generation length is an inherent consequence of reduced model capacity or can be mitigated through improved optimization remains unclear.
Future work could address this issue by developing advanced sparse optimization objectives that jointly account for reasoning quality, sparsity, and generation cost.

\section*{Ethics Statement}

This work studies model pruning and does not involve human subjects or the collection of personal or sensitive data.
Our experiments use existing pretrained language models and publicly available training and evaluation datasets.
\section*{Reproducibility Statement}

We provide the full description of \method and its optimization procedure in Section~\ref{sec:method}, with additional algorithmic details in the appendix.
The experimental setup, including datasets, model configurations, training hyperparameters, pruning settings, and evaluation protocols, is documented in Appendix~\ref{app:setup}, and full task-wise results and additional analyses are also provided in the appendix.
Code is available at \url{https://github.com/LOG-postech/scout}.

\section*{AI Use Statement}

Generative AI tools were used to assist with research discussions, including refining ideas and hypotheses developed by the authors, providing feedback on research methodology and experimental design, analyzing and interpreting experimental results, and assisting with theoretical arguments, mathematical claims, and proofs. They were also used to assist with method implementation and debugging, literature search and summarization, translation, and editing manuscript drafts for clarity and presentation. 
Generative AI tools were not used to generate synthetic datasets, clean or reformat datasets, or conduct qualitative or thematic data analysis. 
All research decisions, experimental results, mathematical claims and proofs, and final manuscript content were reviewed and verified by the authors. The authors take full responsibility for the content of this work.

\subsubsection*{Acknowledgments}
This work was partly supported by the Institute of Information \& communications Technology Planning \& Evaluation (IITP) grant funded by the Korean government (MSIT) (RS-2019-II191906, Artificial Intelligence Graduate School Program (POSTECH); RS-2024-00457882, National AI Research Lab Project; RS-2026-25507427, Development of Efficient Architectures and Training Techniques for High-Performance Lightweight AI Models), the Korea Basic Science Institute (National Research Facilities and Equipment Center) grant funded by the Korean government (MSIT) (RS-2026-25500419), and the National Research Foundation of Korea (NRF) grant funded by the Korean government (MSIT) (RS-2023-00210466, RS-2025-02264052).
This work was supported by the National Research Foundation of Korea (NRF) grant funded by the Korean government (MSIT) in 2026 (Grant No.\ RS-2026-25612350, Project Title: Development of an End-to-End Design and Validation Framework for Mathematically Principled Next-Generation AI Architectures and Learning Algorithms).
This work was also supported by the Institute of Information \& Communications Technology Planning \& Evaluation (IITP) grant funded by the Korea government (MND) (No.\ RS-2026-25551943, Military-Industry-Academia Cooperation Center (Seoul (Yongsan))).

\bibliography{iclr2027_conference}
\bibliographystyle{iclr2027_conference}

\appendix
\section{Algorithm and Implementation Details}
\label{app:algorithm}

\paragraph{Pruning scope.} We prune every linear layer inside the transformer blocks (attention projections and MLP projections) with a single \emph{global} sparsity budget shared across layers, so the per-layer sparsity is determined by saliency rather than fixed in advance. The token embedding and the output head are left dense. Masks are applied as hard zeros: inactive weights are zero at the start of every optimizer step, while gradients and Adam moments are maintained for all coordinates so that inactive coordinates can be scored and revived (Appendix~\ref{sec:appendix-saliency}).

\paragraph{Saliency.}
The score
$s_{t,i}=|\widetilde{\weights}_{t,i}|\sqrt{v_{t,i}}$
of Equation~\ref{eq:saliency-score} reads $v_{t,i}$ directly from Adam's
second-moment state (\texttt{exp\_avg\_sq}, $\beta_2=0.999$; Table~\ref{tab:app-train}),
which is maintained for every coordinate including inactive ones.
Ranking by $s_{t,i}$ is equivalent to ranking by $v_{t,i}\widetilde{\weights}_{t,i}^{\,2}$, which is what the implementation computes.
The target mask $\mask_t^\star$ is the global top-$K$ under $s_t$.
We find the corresponding score threshold by logarithmic-space bisection,
separately from the search over the transition size described next.

\paragraph{Empirical trust-region constraint.} At a projection event, we estimate the KL change induced by the mask transition on a screening set $C_t$ of four sequences of 512 tokens drawn from the current rollout cache, averaged over valid token positions:
\begin{equation}
\widehat D_t(k)=\frac{1}{|\mathcal C_t|}\sum_{h\in\mathcal C_t} D_{\mathrm{KL}}\!\left(\student_{\widetilde{\weights}_t,\mask_{t-1}}(\cdot\mid h)\,\Big\|\,\student_{\widetilde{\weights}_t,\mask_t^{(k)}}(\cdot\mid h)\right),
\label{eq:empirical-kl}
\end{equation}
where the reference is the model immediately before the transition, not the dense model. The forward pass of the reference is computed once per event and cached, so each candidate $k$ costs one forward pass of the candidate model. The accepted transition is
\begin{equation}
k_t^\star=\max\{k\in\mathcal K_t^{\mathrm{eval}}:\widehat D_t(k)\le\delta\},
\label{eq:accepted-k}
\end{equation}
where $\mathcal K_t^{\mathrm{eval}}\subseteq\{0,\dots,|\mathcal P_t|\}$ is the finite set of candidates actually evaluated.

\paragraph{Warm-started search over the transition size.} Evaluating every $k$ is unnecessary. Assuming $\widehat D_t(k)$ is non-decreasing in $k$, we locate $k_t^\star$ with at most six evaluations per event:
\begin{enumerate}
\item \emph{Warm start.} Evaluate the $k^\star$ accepted at the previous event. Because sparsity grows continuously, consecutive solutions are close.
\item \emph{Doubling.} If the warm start passes, increase $k$ by a step that doubles after each pass until a candidate fails; the first failing $k$ is an upper bracket. If the warm start fails, it is the upper bracket.
\item \emph{Bisection.} Spend the remaining budget bisecting the bracket, stopping early when it closes.
\item Accept the largest passing $k$ and store it as the next warm start.
\end{enumerate}
In practice the search converges in one or two evaluations. Monotonicity is an assumption, not a guarantee: if it fails, the search still returns a $k$ that satisfies $\widehat D_t(k)\le\delta$, so the constraint is never violated and the solution is merely conservative. Because $|\mathcal C_t|$ is small and the reference forward is cached, the total cost of screening over a run is below $1\%$ of the training FLOPs, even at the six-evaluation cap.

\paragraph{KL drift from weight updates.} \method explicitly screens mask transitions, assuming that individual continuous weight updates induce relatively small distributional changes. To examine this assumption, we measure the KL divergence after individual weight updates and cumulatively over the $S_{\mathrm{proj}}=8$ updates between mask projections, on Qwen3-1.7B at 70\% sparsity ($\delta=0.02$). As shown in \Cref{tab:app-weight-kl}, individual weight updates induce a small KL divergence (mean 0.0014, maximum 0.0053), below the threshold $\delta$. Although the accumulated KL over eight updates can be larger (up to 0.086), gradients are recomputed at the current weights after each step, allowing the optimization direction to adapt as the model changes. Thus, a larger cumulative KL does not necessarily violate the locality assumption underlying individual weight updates.

\begin{table}[h]
\caption{KL drift from weight updates on Qwen3-1.7B at 70\% sparsity ($\delta=0.02$). ``Single weight update'' is the KL divergence induced by one optimizer step; ``Between mask projections'' is the KL divergence accumulated over the eight optimizer steps between consecutive mask updates.}
\label{tab:app-weight-kl}
\centering\small
\setlength{\tabcolsep}{6pt}
\begin{tabular}{lcccc}
\toprule
Measurement & Mean KL & Median KL & 95th percentile & Max KL \\
\midrule
Single weight update & 0.0014 & 0.0011 & 0.0029 & 0.0053 \\
Between mask projections (8 steps) & 0.015 & 0.0076 & 0.047 & 0.086 \\
\bottomrule
\end{tabular}
\end{table}

\paragraph{Sparsification trajectory.} \method starts from the dense model ($0\%$ sparsity) and each projection event moves as far along the prune--revive path as the trust region allows. On Qwen3-4B at 70\%, the target is reached at step 232 of 2048; the remaining steps perform saliency-ordered swaps at fixed sparsity under the same rule, and the accepted transition size shrinks as training proceeds.

\paragraph{Ablation arms.} ``w/o TR'' skips the search at the first projection event and accepts $k=|\mathcal P_t|$, i.e., the full target mask, and thereafter follows the same training schedule. ``w/o on-policy'' removes on-policy information from both steps: it sets $\lambda_{\mathrm{OPD}}=0$ in Equation~\ref{eq:recovery-objective}, rebalances the remaining two terms, and evaluates the trust-region screen on sequences from the fixed corpus instead of the rollout cache. ``w/o TR and on-policy'' applies both changes; ``w/o offline KD'' sets $\lambda_{\mathrm{KD}}=0$ analogously.

Algorithm~\ref{alg:scout-full} summarizes the full procedure.

\begin{algorithm}[h]
\caption{\method with warm-started trust-region search.}
\label{alg:scout-full}
\footnotesize
\begin{algorithmic}[1]
\Require dense model $\dense$, target budget $K$, radius $\delta$,
projection interval $S_{\mathrm{proj}}$, refresh interval $S_{\mathrm{ref}}$,
steps $T$

\State $\weights_0\gets$ dense weights, $\mask_0\gets\mathbf 1$,
$k^{\mathrm{ws}}\gets 0$;
initialize Adam state for all coordinates;
fill rollout cache $\mathcal C_0$ from
$\student_{\weights_0,\mask_0}$

\For{$j=0,\ldots,T-1$}

    \State $\widetilde{\weights}_{j+1}
    \gets
    \operatorname{AdamStep}
    \bigl(\weights_j,\nabla_{\weights}\mathcal L_j\bigr)$
    \Comment{before reapplying the mask}

    \If{$(j+1)\bmod S_{\mathrm{proj}}=0$}

        \State $\mask^\star
        \gets \operatorname{TopK}(s_{j+1})$,
        \quad
        $s_{j+1,i}
        =|\widetilde{\weights}_{j+1,i}|\sqrt{v_{j+1,i}}$

        \State $\mathcal P
        \gets \mask_j\setminus\mask^\star$
        (ascending saliency),
        \quad
        $\mathcal R
        \gets \mask^\star\setminus\mask_j$
        (descending saliency)

        \State draw screening set
        $\mathcal B_j$ ($4\times512$ tokens) from $\mathcal C_j$;
        cache reference logits of
        $\student_{\widetilde{\weights}_{j+1},\mask_j}$
        on $\mathcal B_j$

        \State $k^\star
        \gets
        \operatorname{WarmStartedSearch}
        \bigl(
        k^{\mathrm{ws}},
        k\mapsto\widehat D(k)
        \text{ via Eq.~\ref{eq:empirical-kl}},
        \delta,
        \text{max 6 evals}
        \bigr)$

        \State $\mask_{j+1}
        \gets
        (\mask_j\setminus\mathcal P^{[k^\star]})
        \cup
        \mathcal R^{[\min(k^\star,|\mathcal R|)]}$;
        \quad
        $k^{\mathrm{ws}}\gets k^\star$

    \Else
        \State $\mask_{j+1}\gets\mask_j$
    \EndIf

    \State $\weights_{j+1}
    \gets
    \widetilde{\weights}_{j+1}\odot\mask_{j+1}$
    \Comment{reapply hard mask}

    \If{$(j+1)\bmod S_{\mathrm{ref}}=0$}
        \State refill $\mathcal C_{j+1}$ with rollouts from
        $\student_{\weights_{j+1},\mask_{j+1}}$
    \Else
        \State $\mathcal C_{j+1}\gets\mathcal C_j$
    \EndIf

\EndFor

\State \Return $\student_{\weights_T,\mask_T}$
\end{algorithmic}
\end{algorithm}     %

\section{Experimental Details}
\label{app:setup}

\subsection{Data and Training}
\label{sec:appendix-training}

All training and calibration data are drawn from a fixed mixture of
80\% OpenThoughts3 and 20\% FineWeb.
OpenThoughts3 provides long reasoning traces on mathematics, code, and
science prompts, while FineWeb provides general web text.
For on-policy training, we retain only the OpenThoughts3 prompts and
regenerate their completions with the current sparse model.
None of the evaluation benchmarks is included in the training or
calibration data.

One-shot methods (SparseGPT, SparseLLM, and ALPS) are calibrated on
128 sequences of 2{,}048 tokens (0.26M tokens) sampled from this mixture.
The ``+RAC'' variants follow \citet{lucas2026reasoning}: the OpenThoughts3
completions in the calibration set are replaced with traces generated by
the dense model on the same prompts.
Training-based methods (\method and ALPS+training) process 134.2M tokens
from the same fixed mixture.
For the controlled training-based comparison, they use the same training
data and fixed-corpus token budget.

We use the same training configuration for \method across model scales and
sparsity levels, except for the learning rate $\eta$ and trust-region budget
$\delta$.
The NTP, KD, and OPD terms in
Equation~\ref{eq:recovery-objective} are equally weighted.
On-policy rollouts are generated by the current sparse model and refreshed
every $S_{\mathrm{ref}}=32$ optimizer steps.
The rollout cache contains 256 responses, each with a maximum length of
512 tokens, and the mask is updated every $S_{\mathrm{proj}}=8$ optimizer
steps.
Results with 2{,}048-token rollouts are reported in \Cref{sec:appendix-rollout-length}.
Table~\ref{tab:app-train} summarizes the shared hyperparameters.

\begin{table}[h]
\caption{Global hyperparameters of \method shared across model scales and
sparsity levels.}
\label{tab:app-train}
\centering
\small
\begin{tabular}{lc}
\toprule
Hyperparameter & Value \\
\midrule
Optimizer & Adam $(\beta_1,\beta_2)=(0.9,0.999)$ \\
Optimizer steps & 2{,}048 \\
Global batch size & 8 \\
Sequence length & 8{,}192 \\
Training tokens & 134.2M \\
LR schedule & Cosine \\
Warm-up steps & 256 \\
Gradient clipping & 1.0 \\
Loss ratio (NTP:KD:OPD) & $1:1:1$ \\
Rollout length & 512 tokens \\
Rollout temperature & 0.6 \\
Rollout cache size & 256 \\
Rollout refresh interval $S_{\mathrm{ref}}$ & 32 \\
Projection interval $S_{\mathrm{proj}}$ & 8 \\
Trust-region screening set & $4\times512$ tokens \\
Pruning scope & Global \\
\bottomrule
\end{tabular}
\end{table}

Table~\ref{tab:app-setting-hparams} reports the learning rate and trust-region
budget $\delta$ used for each model--sparsity setting.
The latter is restricted to a small discrete set.

\begin{table}[h]
\caption{Learning rate $\eta$ and trust-region budget $\delta$ used across
model scales and sparsity levels. Darker shading indicates a larger value
within each hyperparameter.}
\label{tab:app-setting-hparams}
\centering
\small
\setlength{\tabcolsep}{10pt}
\begin{tabular}{ccccc}
\toprule
& Sparsity & Qwen3-1.7B & Qwen3-4B & Qwen3-8B \\
\midrule
\multirow{4}{*}{$\eta$}
& 50\% & \cellcolor{black!6}5e-5  & \cellcolor{black!6}5e-5  & \cellcolor{black!6}5e-5 \\
& 60\% & \cellcolor{black!6}5e-5  & \cellcolor{black!6}5e-5  & \cellcolor{black!6}5e-5 \\
& 70\% & \cellcolor{black!13}1e-4 & \cellcolor{black!13}1e-4 & \cellcolor{black!13}1e-4 \\
& 80\% & \cellcolor{black!13}1e-4 & \cellcolor{black!13}1e-4 & \cellcolor{black!13}1e-4 \\
\midrule
\multirow{4}{*}{$\delta$}
& 50\% & \cellcolor{black!12}0.02 & \cellcolor{black!6}0.01  & \cellcolor{black!6}0.01 \\
& 60\% & \cellcolor{black!12}0.02  & \cellcolor{black!12}0.02 & \cellcolor{black!6}0.01 \\
& 70\% & \cellcolor{black!12}0.02 & \cellcolor{black!12}0.02 & \cellcolor{black!18}0.03 \\
& 80\% & \cellcolor{black!12}0.02 & \cellcolor{black!12}0.02 & \cellcolor{black!18}0.03 \\
\bottomrule
\end{tabular}
\end{table}

\subsection{Evaluation}
\label{sec:appendix-eval}

All models are evaluated in Qwen3 thinking mode using the recommended
sampling parameters: temperature 0.6, top-$p$ 0.95, and top-$k$ 20.
Unless otherwise noted, each pruned model is evaluated three times with different
sampling seeds, and we report the mean and standard deviation across these evaluations.
The reported standard deviation therefore measures stochastic decoding
variance for a fixed pruned model.

Table~\ref{tab:app-eval} summarizes the generation budget and metric for
each benchmark.
A response that reaches \texttt{max\_new\_tokens} is counted as
\emph{truncated}.
Scoring is performed independently of truncation: the benchmark-specific
answer extraction rule is applied to the generated text even when the
generation reaches the cutoff.
Thus, a truncated response can still be scored as correct if a valid answer
is produced before the limit.
The generation budgets are chosen such that dense models are truncated on
only 1--4\% of prompts (Table~\ref{tab:app-truncation}).

\begin{table}[h]
\caption{Evaluation protocol.}
\label{tab:app-eval}
\centering
\small
\begin{tabular}{lrrl}
\toprule
Benchmark & \texttt{max\_new\_tokens} & \texttt{max\_model\_len} & Metric \\
\midrule
MATH-500      & 16{,}384 & 17{,}408 & pass@1 \\
IFEval        & 16{,}384 & 17{,}408 & prompt-level strict accuracy \\
LiveCodeBench & 32{,}768 & 33{,}792 & pass@1 \\
GSM8K         & 8{,}192  & 9{,}216  & extractive match \\
\bottomrule
\end{tabular}
\end{table}         %
\section{Full Results}
\label{sec:appendix-full-results}

Tables~\ref{tab:app-4b}, \ref{tab:app-1_7b}, and~\ref{tab:app-8b} give task-wise results for Qwen3-4B, 1.7B, and 8B across sparsity levels. Table~\ref{tab:app-ablation} gives the task-wise component ablation summarized in Figure~\ref{fig:abl}, including an additional arm without offline KD. Table~\ref{tab:app-truncation} gives per-task truncation rates at 70\% and 80\%.

Three observations not visible in the main text. First, on Qwen3-8B the gain of \method over ALPS+training is already positive at 50\% and 60\% ($+1.2$, $+1.7$; three seeds each), unlike on 1.7B and 4B, so the sparsity at which mask adaptation begins to help is not fixed across scales. Second, the fixed-corpus terms are not redundant with on-policy distillation. On Qwen3-4B at 70\%, removing offline KD costs 3.3 points, more than removing the on-policy term, and training on the on-policy term alone drops to 37.0, with generation lengths that run to the budget on most prompts: on-policy distillation without an anchor on reference text lets generations grow unchecked. The NTP and KD terms supply that anchor, and the on-policy term then corrects the model on the states it visits (Appendix~\ref{sec:appendix-klgap}). Third, the dense-generated calibration traces of RAC show no consistent benefit on Qwen3-8B (single seeds): they lower ALPS at every sparsity ($-3.0$, $-1.3$, $-6.6$ at 50--70\%) and change SparseGPT by $-0.8$, $+1.1$, and $+2.1$, so the moderate-sparsity gain seen on 4B does not transfer to the larger model.

\begin{table}[h]
\caption{Task-wise accuracy (\%) on Qwen3-4B across unstructured sparsity levels, mean{\tiny$\pm$std} over three seeds; $\dagger$/$\ddagger$ mark two/one seeds. Bold marks the best pruned value in each column of a block.}
\label{tab:app-4b}
\centering\small
\setlength{\tabcolsep}{3.5pt}
\renewcommand{\arraystretch}{1.1}
\begin{tabular}{llrrrrr}
\toprule
Sparsity & Method & MATH & LCB & GSM8K & IFEval & Avg \\
\midrule
Dense & Dense & 94.4{\tiny$\pm$0.5} & 52.6{\tiny$\pm$1.1} & 93.7{\tiny$\pm$0.1} & 81.9{\tiny$\pm$1.5} & 80.64{\tiny$\pm$0.40} \\
\midrule
\multirow{7}{*}{50\%} & SparseGPT & 86.0{\tiny$\pm$0.9} & 22.4{\tiny$\pm$1.7} & 91.0{\tiny$\pm$0.6} & 63.4{\tiny$\pm$1.7} & 65.70{\tiny$\pm$0.91} \\
& SparseGPT+RAC & 89.1{\tiny$\pm$0.3} & 29.1{\tiny$\pm$3.2} & 90.4{\tiny$\pm$0.5} & 59.5{\tiny$\pm$0.4} & 67.01{\tiny$\pm$0.99} \\
& SparseLLM & 89.9{\tiny$\pm$0.6} & 33.1{\tiny$\pm$0.8} & 90.7{\tiny$\pm$0.4} & 67.2{\tiny$\pm$1.5} & 70.20{\tiny$\pm$0.45} \\
& ALPS & \textbf{92.1}{\tiny$\pm$0.3} & 32.1{\tiny$\pm$1.5} & 91.8{\tiny$\pm$0.1} & 68.3{\tiny$\pm$1.0} & 71.08{\tiny$\pm$0.59} \\
& ALPS+RAC & 91.2{\tiny$\pm$1.1} & 35.8{\tiny$\pm$1.0} & 91.8{\tiny$\pm$0.1} & 67.8{\tiny$\pm$1.0} & 71.67{\tiny$\pm$0.44} \\
& ALPS+training & \textbf{92.1}{\tiny$\pm$0.8} & 40.9{\tiny$\pm$2.1} & 90.8{\tiny$\pm$0.2} & \textbf{71.2}{\tiny$\pm$2.6} & 73.77{\tiny$\pm$0.46} \\
& \shd \method (Ours) & \shd 91.7{\tiny$\pm$0.9} & \shd \textbf{42.4}{\tiny$\pm$0.9} & \shd \textbf{92.5}{\tiny$\pm$0.6} & \shd 69.6{\tiny$\pm$1.2} & \shd \textbf{74.03}{\tiny$\pm$0.34} \\
\midrule
\multirow{7}{*}{60\%} & SparseGPT & 53.7{\tiny$\pm$0.3} & 0.1{\tiny$\pm$0.2} & 72.5{\tiny$\pm$1.1} & 22.4{\tiny$\pm$1.3} & 37.17{\tiny$\pm$0.59} \\
& SparseGPT+RAC & 61.3{\tiny$\pm$0.6} & 0.6{\tiny$\pm$0.4} & 81.2{\tiny$\pm$0.9} & 22.8{\tiny$\pm$1.2} & 41.49{\tiny$\pm$0.35} \\
& SparseLLM & 73.9{\tiny$\pm$1.3} & 4.8{\tiny$\pm$1.3} & 85.0{\tiny$\pm$0.5} & 34.1{\tiny$\pm$1.0} & 49.47{\tiny$\pm$0.47} \\
& ALPS & 82.5{\tiny$\pm$0.7} & 12.7{\tiny$\pm$0.4} & 87.0{\tiny$\pm$0.5} & 34.3{\tiny$\pm$0.2} & 54.12{\tiny$\pm$0.15} \\
& ALPS+RAC & 80.6{\tiny$\pm$0.5} & 6.5{\tiny$\pm$0.9} & 87.2{\tiny$\pm$0.4} & 35.4{\tiny$\pm$0.1} & 52.41{\tiny$\pm$0.26} \\
& ALPS+training & \textbf{87.7}{\tiny$\pm$0.3} & \textbf{30.6}{\tiny$\pm$2.6} & 89.2{\tiny$\pm$0.6} & 55.2{\tiny$\pm$1.7} & 65.67{\tiny$\pm$0.34} \\
& \shd \method (Ours) & \shd 87.1{\tiny$\pm$0.3} & \shd 28.2{\tiny$\pm$0.9} & \shd \textbf{89.8}{\tiny$\pm$0.4} & \shd \textbf{57.9}{\tiny$\pm$1.7} & \shd \textbf{65.76}{\tiny$\pm$0.21} \\
\midrule
\multirow{8}{*}{70\%} & SparseGPT & 11.9{\tiny$\pm$1.6} & 0.0{\tiny$\pm$0.0} & 22.0{\tiny$\pm$0.3} & 11.8{\tiny$\pm$0.8} & 11.40{\tiny$\pm$0.54} \\
& SparseGPT+RAC & 13.8{\tiny$\pm$0.5} & 0.0{\tiny$\pm$0.0} & 8.2{\tiny$\pm$0.5} & 9.4{\tiny$\pm$1.4} & 7.84{\tiny$\pm$0.42} \\
& SparseLLM & 30.8{\tiny$\pm$2.2} & 0.0{\tiny$\pm$0.0} & 41.7{\tiny$\pm$1.8} & 15.2{\tiny$\pm$0.8} & 21.91{\tiny$\pm$0.43} \\
& ALPS & 39.2{\tiny$\pm$1.0} & 0.0{\tiny$\pm$0.0} & 46.7{\tiny$\pm$1.0} & 16.3{\tiny$\pm$0.6} & 25.56{\tiny$\pm$0.23} \\
& ALPS+RAC & 30.5{\tiny$\pm$1.7} & 0.0{\tiny$\pm$0.0} & 43.9{\tiny$\pm$2.0} & 15.3{\tiny$\pm$0.8} & 22.44{\tiny$\pm$1.05} \\
& ALPS+training (NTP+KD) & 72.2{\tiny$\pm$1.9} & 6.6{\tiny$\pm$1.1} & 79.6{\tiny$\pm$0.1} & 28.2{\tiny$\pm$2.3} & 46.64{\tiny$\pm$0.32} \\
& ALPS+training & 73.3{\tiny$\pm$0.5} & 9.6{\tiny$\pm$0.8} & 82.9{\tiny$\pm$0.5} & 31.6{\tiny$\pm$0.6} & 49.36{\tiny$\pm$0.47} \\
& \shd \method (Ours) & \shd \textbf{78.2}{\tiny$\pm$2.2} & \shd \textbf{11.2}{\tiny$\pm$1.3} & \shd \textbf{84.4}{\tiny$\pm$1.0} & \shd \textbf{40.0}{\tiny$\pm$0.4} & \shd \textbf{53.44}{\tiny$\pm$1.07} \\
\midrule
\multirow{5}{*}{80\%} & SparseLLM & 2.4{\tiny$\pm$1.2} & 0.0{\tiny$\pm$0.0} & 0.8{\tiny$\pm$0.1} & 8.1{\tiny$\pm$0.2} & 2.81{\tiny$\pm$0.36} \\
& ALPS & 3.3{\tiny$\pm$0.3} & 0.0{\tiny$\pm$0.0} & 1.5{\tiny$\pm$0.5} & 10.4{\tiny$\pm$0.3} & 3.78{\tiny$\pm$0.17} \\
& ALPS+training (NTP+KD)$^{\dagger}$ & 16.4{\tiny$\pm$0.8} & 0.0{\tiny$\pm$0.0} & 33.7{\tiny$\pm$0.7} & 16.5{\tiny$\pm$1.3} & 16.63{\tiny$\pm$0.30} \\
& ALPS+training & 17.9{\tiny$\pm$0.3} & 0.0{\tiny$\pm$0.0} & 39.1{\tiny$\pm$0.3} & 17.4{\tiny$\pm$1.4} & 18.61{\tiny$\pm$0.41} \\
& \shd \method (Ours) & \shd \textbf{46.1}{\tiny$\pm$1.7} & \shd 0.0{\tiny$\pm$0.0} & \shd \textbf{65.2}{\tiny$\pm$0.8} & \shd \textbf{20.6}{\tiny$\pm$1.5} & \shd \textbf{32.96}{\tiny$\pm$0.16} \\
\bottomrule
\end{tabular}
\end{table}
\renewcommand{\arraystretch}{1}

\begin{table}[h]
\caption{Task-wise accuracy (\%) on Qwen3-1.7B across unstructured sparsity levels, mean{\tiny$\pm$std} over three seeds; $\dagger$/$\ddagger$ mark two/one seeds. Bold marks the best pruned value in each column of a block.}
\label{tab:app-1_7b}
\centering\small
\setlength{\tabcolsep}{3.5pt}
\renewcommand{\arraystretch}{1.1}
\begin{tabular}{llrrrrr}
\toprule
Sparsity & Method & MATH & LCB & GSM8K & IFEval & Avg \\
\midrule
Dense & Dense & 89.2{\tiny$\pm$1.8} & 33.7{\tiny$\pm$1.3} & 88.1{\tiny$\pm$0.2} & 70.7{\tiny$\pm$0.4} & 70.43{\tiny$\pm$0.04} \\
\midrule
\multirow{7}{*}{50\%} & SparseGPT & 57.1{\tiny$\pm$2.9} & 0.0{\tiny$\pm$0.0} & 76.2{\tiny$\pm$0.0} & 24.9{\tiny$\pm$0.6} & 39.57{\tiny$\pm$0.84} \\
& SparseGPT+RAC & 50.1{\tiny$\pm$0.3} & 1.4{\tiny$\pm$0.9} & 68.5{\tiny$\pm$1.1} & 22.2{\tiny$\pm$2.1} & 35.53{\tiny$\pm$0.51} \\
& SparseLLM & 55.2{\tiny$\pm$1.2} & 2.5{\tiny$\pm$0.2} & 73.4{\tiny$\pm$1.2} & 32.9{\tiny$\pm$1.1} & 41.00{\tiny$\pm$0.33} \\
& ALPS & \textbf{80.3}{\tiny$\pm$1.6} & 12.7{\tiny$\pm$0.0} & 75.1{\tiny$\pm$0.6} & 42.9{\tiny$\pm$0.8} & 52.77{\tiny$\pm$0.32} \\
& ALPS+RAC & 78.9{\tiny$\pm$0.3} & 10.9{\tiny$\pm$0.9} & 82.7{\tiny$\pm$0.6} & 50.5{\tiny$\pm$1.3} & 55.74{\tiny$\pm$0.54} \\
& ALPS+training & 79.2{\tiny$\pm$0.3} & \textbf{16.4}{\tiny$\pm$1.3} & 84.3{\tiny$\pm$0.7} & \textbf{54.3}{\tiny$\pm$2.4} & \textbf{58.56}{\tiny$\pm$0.80} \\
& \shd \method (Ours) & \shd 78.6{\tiny$\pm$1.2} & \shd 12.4{\tiny$\pm$2.5} & \shd \textbf{84.4}{\tiny$\pm$0.7} & \shd 50.1{\tiny$\pm$0.5} & \shd 56.38{\tiny$\pm$0.70} \\
\midrule
\multirow{7}{*}{60\%} & SparseGPT & 0.2{\tiny$\pm$0.2} & 0.0{\tiny$\pm$0.0} & 29.0{\tiny$\pm$1.3} & 13.7{\tiny$\pm$0.0} & 10.72{\tiny$\pm$0.33} \\
& SparseGPT+RAC & 14.1{\tiny$\pm$0.6} & 0.0{\tiny$\pm$0.0} & 19.8{\tiny$\pm$1.1} & 15.7{\tiny$\pm$0.5} & 12.40{\tiny$\pm$0.54} \\
& SparseLLM & 27.6{\tiny$\pm$0.2} & 0.0{\tiny$\pm$0.0} & 39.3{\tiny$\pm$1.7} & 9.7{\tiny$\pm$1.3} & 19.14{\tiny$\pm$0.24} \\
& ALPS & 56.5{\tiny$\pm$0.5} & 0.0{\tiny$\pm$0.0} & 60.2{\tiny$\pm$0.6} & 19.8{\tiny$\pm$0.2} & 34.12{\tiny$\pm$0.27} \\
& ALPS+RAC & 46.3{\tiny$\pm$0.3} & 0.0{\tiny$\pm$0.0} & 60.9{\tiny$\pm$0.3} & 22.7{\tiny$\pm$1.0} & 32.48{\tiny$\pm$0.34} \\
& ALPS+training & \textbf{69.1}{\tiny$\pm$0.6} & \textbf{8.1}{\tiny$\pm$1.1} & 78.2{\tiny$\pm$0.9} & \textbf{38.4}{\tiny$\pm$2.0} & \textbf{48.44}{\tiny$\pm$0.57} \\
& \shd \method (Ours) & \shd 66.9{\tiny$\pm$1.4} & \shd 3.7{\tiny$\pm$0.6} & \shd \textbf{79.0}{\tiny$\pm$0.5} & \shd 37.6{\tiny$\pm$0.9} & \shd 46.79{\tiny$\pm$0.40} \\
\midrule
\multirow{7}{*}{70\%} & SparseGPT & 0.0{\tiny$\pm$0.0} & 0.0{\tiny$\pm$0.0} & 0.0{\tiny$\pm$0.0} & 13.1{\tiny$\pm$0.8} & 3.28{\tiny$\pm$0.21} \\
& SparseGPT+RAC & 0.9{\tiny$\pm$0.5} & 0.0{\tiny$\pm$0.0} & 0.2{\tiny$\pm$0.1} & 11.6{\tiny$\pm$0.8} & 3.21{\tiny$\pm$0.10} \\
& SparseLLM & 3.9{\tiny$\pm$1.8} & 0.0{\tiny$\pm$0.0} & 1.6{\tiny$\pm$0.3} & 12.7{\tiny$\pm$1.2} & 4.53{\tiny$\pm$0.13} \\
& ALPS & 8.2{\tiny$\pm$0.9} & 0.0{\tiny$\pm$0.0} & 7.5{\tiny$\pm$0.3} & 12.1{\tiny$\pm$0.6} & 6.95{\tiny$\pm$0.36} \\
& ALPS+RAC & 5.8{\tiny$\pm$1.2} & 0.0{\tiny$\pm$0.0} & 0.3{\tiny$\pm$0.0} & 13.6{\tiny$\pm$0.4} & 4.92{\tiny$\pm$0.32} \\
& ALPS+training & 27.1{\tiny$\pm$1.0} & 0.0{\tiny$\pm$0.0} & 40.1{\tiny$\pm$1.3} & 18.8{\tiny$\pm$0.8} & 21.51{\tiny$\pm$0.21} \\
& \shd \method (Ours) & \shd \textbf{45.7}{\tiny$\pm$1.3} & \shd \textbf{1.1}{\tiny$\pm$0.4} & \shd \textbf{63.4}{\tiny$\pm$0.7} & \shd \textbf{24.5}{\tiny$\pm$1.0} & \shd \textbf{33.67}{\tiny$\pm$0.67} \\
\midrule
\multirow{1}{*}{80\%} & \shd \method (Ours) & \shd \textbf{8.7}{\tiny$\pm$0.4} & \shd 0.0{\tiny$\pm$0.0} & \shd \textbf{19.6}{\tiny$\pm$0.2} & \shd \textbf{17.2}{\tiny$\pm$0.6} & \shd \textbf{11.37}{\tiny$\pm$0.29} \\
\bottomrule
\end{tabular}
\end{table}
\renewcommand{\arraystretch}{1}

\begin{table}[h]
\caption{Task-wise accuracy (\%) on Qwen3-8B across unstructured sparsity levels, mean{\tiny$\pm$std} over three seeds; $\dagger$/$\ddagger$ mark two/one seeds. Bold marks the best pruned value in each column of a block.}
\label{tab:app-8b}
\centering\small
\setlength{\tabcolsep}{3.5pt}
\renewcommand{\arraystretch}{1.1}
\begin{tabular}{llrrrrr}
\toprule
Sparsity & Method & MATH & LCB & GSM8K & IFEval & Avg \\
\midrule
Dense & Dense & 95.3{\tiny$\pm$1.0} & 56.8{\tiny$\pm$0.6} & 95.1{\tiny$\pm$0.4} & 84.1{\tiny$\pm$0.4} & 82.84{\tiny$\pm$0.14} \\
\midrule
\multirow{7}{*}{50\%} & SparseGPT & 91.4{\tiny$\pm$0.5} & 41.3{\tiny$\pm$0.6} & 93.2{\tiny$\pm$0.1} & 68.9{\tiny$\pm$0.4} & 73.69{\tiny$\pm$0.35} \\
& SparseGPT+RAC & 91.6{\tiny$\pm$0.4} & 38.6{\tiny$\pm$0.9} & 93.2{\tiny$\pm$0.3} & 68.9{\tiny$\pm$1.6} & 73.08{\tiny$\pm$0.23} \\
& SparseLLM & 92.5{\tiny$\pm$0.4} & 42.4{\tiny$\pm$1.1} & 92.7{\tiny$\pm$0.2} & 75.4{\tiny$\pm$0.4} & 75.74{\tiny$\pm$0.32} \\
& ALPS & \textbf{93.7}{\tiny$\pm$0.4} & 48.9{\tiny$\pm$2.1} & \textbf{93.5}{\tiny$\pm$0.3} & \textbf{77.7}{\tiny$\pm$1.2} & \textbf{78.43}{\tiny$\pm$0.97} \\
& ALPS+RAC & 92.9{\tiny$\pm$0.6} & 44.8{\tiny$\pm$1.9} & 93.1{\tiny$\pm$0.1} & 74.2{\tiny$\pm$1.3} & 76.22{\tiny$\pm$0.87} \\
& ALPS+training & 92.2{\tiny$\pm$0.3} & 46.6{\tiny$\pm$1.9} & 93.2{\tiny$\pm$0.2} & 74.6{\tiny$\pm$1.3} & 76.66{\tiny$\pm$0.54} \\
& \shd \method (Ours) & \shd 92.7{\tiny$\pm$0.3} & \shd \textbf{49.9}{\tiny$\pm$2.4} & \shd 93.5{\tiny$\pm$0.6} & \shd 75.5{\tiny$\pm$1.2} & \shd 77.90{\tiny$\pm$0.74} \\
\midrule
\multirow{7}{*}{60\%} & SparseGPT & 74.2{\tiny$\pm$0.2} & 2.4{\tiny$\pm$0.2} & 89.5{\tiny$\pm$0.7} & 29.7{\tiny$\pm$0.6} & 48.94{\tiny$\pm$0.22} \\
& SparseGPT+RAC & 79.7{\tiny$\pm$2.8} & 0.9{\tiny$\pm$0.4} & 89.7{\tiny$\pm$0.2} & 29.8{\tiny$\pm$0.1} & 50.02{\tiny$\pm$0.72} \\
& SparseLLM & 83.1{\tiny$\pm$1.1} & 24.1{\tiny$\pm$1.3} & 90.7{\tiny$\pm$0.4} & 54.8{\tiny$\pm$1.3} & 63.19{\tiny$\pm$0.41} \\
& ALPS & 88.4{\tiny$\pm$1.3} & 32.7{\tiny$\pm$0.6} & 91.6{\tiny$\pm$0.2} & 54.0{\tiny$\pm$0.7} & 66.67{\tiny$\pm$0.42} \\
& ALPS+RAC & 85.8{\tiny$\pm$0.7} & 30.0{\tiny$\pm$1.9} & 90.2{\tiny$\pm$0.1} & 54.8{\tiny$\pm$2.2} & 65.19{\tiny$\pm$0.14} \\
& ALPS+training & 90.5{\tiny$\pm$0.5} & 38.8{\tiny$\pm$0.0} & 90.6{\tiny$\pm$0.4} & 64.6{\tiny$\pm$1.3} & 71.14{\tiny$\pm$0.34} \\
& \shd \method (Ours) & \shd \textbf{90.7}{\tiny$\pm$1.1} & \shd \textbf{40.0}{\tiny$\pm$2.1} & \shd \textbf{93.3}{\tiny$\pm$0.2} & \shd \textbf{67.5}{\tiny$\pm$1.2} & \shd \textbf{72.88}{\tiny$\pm$0.39} \\
\midrule
\multirow{8}{*}{70\%} & SparseGPT & 27.5{\tiny$\pm$0.5} & 0.0{\tiny$\pm$0.0} & 52.6{\tiny$\pm$0.8} & 13.7{\tiny$\pm$0.4} & 23.46{\tiny$\pm$0.17} \\
& SparseGPT+RAC & 30.8{\tiny$\pm$1.1} & 0.0{\tiny$\pm$0.0} & 56.1{\tiny$\pm$1.4} & 15.4{\tiny$\pm$1.0} & 25.58{\tiny$\pm$0.08} \\
& SparseLLM & 47.3{\tiny$\pm$1.0} & 0.0{\tiny$\pm$0.0} & 71.2{\tiny$\pm$0.5} & 20.8{\tiny$\pm$1.6} & 34.81{\tiny$\pm$0.76} \\
& ALPS$^{\dagger}$ & 52.1{\tiny$\pm$2.7} & 0.6{\tiny$\pm$0.3} & 71.0{\tiny$\pm$1.2} & 19.5{\tiny$\pm$0.1} & 35.79{\tiny$\pm$1.01} \\
& ALPS+RAC & 39.2{\tiny$\pm$0.6} & 0.1{\tiny$\pm$0.2} & 56.3{\tiny$\pm$0.4} & 21.1{\tiny$\pm$0.8} & 29.16{\tiny$\pm$0.10} \\
& ALPS+training (NTP+KD) & 79.1{\tiny$\pm$1.5} & 18.5{\tiny$\pm$1.8} & 85.1{\tiny$\pm$0.8} & 41.9{\tiny$\pm$0.7} & 56.16{\tiny$\pm$0.82} \\
& ALPS+training & 81.2{\tiny$\pm$1.7} & 18.3{\tiny$\pm$0.4} & 87.0{\tiny$\pm$0.8} & 42.6{\tiny$\pm$1.5} & 57.29{\tiny$\pm$0.48} \\
& \shd \method (Ours) & \shd \textbf{85.1}{\tiny$\pm$0.8} & \shd \textbf{21.0}{\tiny$\pm$1.5} & \shd \textbf{90.3}{\tiny$\pm$0.4} & \shd \textbf{48.7}{\tiny$\pm$0.3} & \shd \textbf{61.29}{\tiny$\pm$0.41} \\
\midrule
\multirow{5}{*}{80\%} & SparseLLM & 4.6{\tiny$\pm$0.2} & 0.0{\tiny$\pm$0.0} & 4.8{\tiny$\pm$0.6} & 11.4{\tiny$\pm$1.5} & 5.19{\tiny$\pm$0.51} \\
& ALPS & 3.9{\tiny$\pm$0.6} & 0.0{\tiny$\pm$0.0} & 5.3{\tiny$\pm$0.3} & 12.9{\tiny$\pm$1.3} & 5.52{\tiny$\pm$0.32} \\
& ALPS+training (NTP+KD) & 36.7{\tiny$\pm$0.8} & 0.4{\tiny$\pm$0.6} & 54.2{\tiny$\pm$0.9} & 18.9{\tiny$\pm$0.3} & 27.53{\tiny$\pm$0.20} \\
& ALPS+training & 41.5{\tiny$\pm$1.1} & 0.1{\tiny$\pm$0.2} & 62.1{\tiny$\pm$1.6} & 17.9{\tiny$\pm$1.0} & 30.41{\tiny$\pm$0.21} \\
& \shd \method (Ours) & \shd \textbf{62.4}{\tiny$\pm$1.1} & \shd \textbf{1.5}{\tiny$\pm$0.4} & \shd \textbf{76.9}{\tiny$\pm$0.8} & \shd \textbf{24.2}{\tiny$\pm$0.9} & \shd \textbf{41.24}{\tiny$\pm$0.56} \\
\bottomrule
\end{tabular}
\end{table}
\renewcommand{\arraystretch}{1}

\begin{table}[h]
\caption{Task-wise component ablation, mean{\tiny$\pm$std} over three seeds; $\dagger$/$\ddagger$ mark two/one seeds. Every arm is matched to its \method reference in learning rate, training objective, projection frequency, and budget. ``w/o TR'' accepts the full target mask at the first projection; ``w/o on-policy'' removes the on-policy term from the objective and screens mask transitions on the fixed corpus instead of the rollout cache; ``w/o TR and on-policy'' does both; ``w/o KD'' sets $\lambda_{\mathrm{KD}}=0$; ``w/o NTP+KD'' sets $\lambda_{\mathrm{NTP}}=\lambda_{\mathrm{KD}}=0$.}
\label{tab:app-ablation}
\centering\small
\setlength{\tabcolsep}{3.5pt}
\renewcommand{\arraystretch}{1.1}
\begin{tabular}{llrrrrr}
\toprule
Setting & Variant & MATH & LCB & GSM8K & IFEval & Avg \\
\midrule
\multirow{2}{*}{Qwen3-1.7B, 50\%} & \shd \method (full) & \shd \textbf{78.6}{\tiny$\pm$1.2} & \shd \textbf{12.4}{\tiny$\pm$2.5} & \shd \textbf{84.4}{\tiny$\pm$0.7} & \shd \textbf{50.1}{\tiny$\pm$0.5} & \shd \textbf{56.38}{\tiny$\pm$0.70} \\
& \method{} w/o on-policy & 78.1{\tiny$\pm$1.9} & 12.2{\tiny$\pm$3.0} & 84.0{\tiny$\pm$0.2} & 49.4{\tiny$\pm$0.9} & 55.94{\tiny$\pm$1.24} \\
\midrule
\multirow{2}{*}{Qwen3-1.7B, 60\%} & \shd \method (full) & \shd \textbf{66.9}{\tiny$\pm$1.4} & \shd \textbf{3.7}{\tiny$\pm$0.6} & \shd \textbf{79.0}{\tiny$\pm$0.5} & \shd \textbf{37.6}{\tiny$\pm$0.9} & \shd \textbf{46.79}{\tiny$\pm$0.40} \\
& \method{} w/o on-policy & 65.6{\tiny$\pm$0.7} & 1.5{\tiny$\pm$0.4} & 77.1{\tiny$\pm$0.6} & 32.8{\tiny$\pm$2.8} & 44.25{\tiny$\pm$0.88} \\
\midrule
\multirow{2}{*}{Qwen3-4B, 50\%} & \shd \method (full) & \shd \textbf{91.7}{\tiny$\pm$0.9} & \shd 42.4{\tiny$\pm$0.9} & \shd \textbf{92.5}{\tiny$\pm$0.6} & \shd 69.6{\tiny$\pm$1.2} & \shd 74.03{\tiny$\pm$0.34} \\
& \method{} w/o on-policy & 91.5{\tiny$\pm$0.6} & \textbf{44.5}{\tiny$\pm$0.6} & 90.8{\tiny$\pm$0.7} & \textbf{72.0}{\tiny$\pm$1.2} & \textbf{74.68}{\tiny$\pm$0.46} \\
\midrule
\multirow{2}{*}{Qwen3-4B, 60\%} & \shd \method (full) & \shd \textbf{87.1}{\tiny$\pm$0.3} & \shd \textbf{28.2}{\tiny$\pm$0.9} & \shd \textbf{89.8}{\tiny$\pm$0.4} & \shd \textbf{57.9}{\tiny$\pm$1.7} & \shd \textbf{65.76}{\tiny$\pm$0.21} \\
& \method{} w/o on-policy & 86.3{\tiny$\pm$1.3} & 26.9{\tiny$\pm$1.3} & 88.6{\tiny$\pm$0.9} & 56.6{\tiny$\pm$1.2} & 64.61{\tiny$\pm$0.86} \\
\midrule
\multirow{6}{*}{Qwen3-4B, 70\%} & \shd \method (full) & \shd \textbf{78.2}{\tiny$\pm$2.2} & \shd \textbf{11.2}{\tiny$\pm$1.3} & \shd 84.4{\tiny$\pm$1.0} & \shd \textbf{40.0}{\tiny$\pm$0.4} & \shd \textbf{53.44}{\tiny$\pm$1.07} \\
& \method{} w/o TR & 62.6{\tiny$\pm$1.2} & 1.7{\tiny$\pm$1.1} & 73.7{\tiny$\pm$0.7} & 31.5{\tiny$\pm$0.9} & 42.39{\tiny$\pm$0.64} \\
& \method{} w/o TR and on-policy & 63.3{\tiny$\pm$2.1} & 3.6{\tiny$\pm$1.2} & 74.3{\tiny$\pm$0.7} & 31.7{\tiny$\pm$1.5} & 43.25{\tiny$\pm$0.83} \\
& \method{} w/o on-policy & 76.9{\tiny$\pm$1.0} & 7.7{\tiny$\pm$1.1} & \textbf{84.8}{\tiny$\pm$0.4} & 37.0{\tiny$\pm$1.3} & 51.59{\tiny$\pm$0.13} \\
& \method{} w/o KD & 72.9{\tiny$\pm$0.3} & 8.0{\tiny$\pm$0.6} & 82.9{\tiny$\pm$0.8} & 36.5{\tiny$\pm$1.2} & 50.08{\tiny$\pm$0.57} \\
& \method{} w/o NTP+KD & 50.2{\tiny$\pm$0.9} & 0.4{\tiny$\pm$0.4} & 77.0{\tiny$\pm$0.6} & 20.6{\tiny$\pm$0.3} & 37.04{\tiny$\pm$0.25} \\
\midrule
\multirow{2}{*}{Qwen3-8B, 60\%} & \shd \method (full) & \shd \textbf{90.7}{\tiny$\pm$1.1} & \shd \textbf{40.0}{\tiny$\pm$2.1} & \shd \textbf{93.3}{\tiny$\pm$0.2} & \shd \textbf{67.5}{\tiny$\pm$1.2} & \shd \textbf{72.88}{\tiny$\pm$0.39} \\
& \method{} w/o TR$^{\ddagger}$ & 85.0 & 23.5 & 88.1 & 63.0 & 64.91 \\
\midrule
\multirow{4}{*}{Qwen3-8B, 70\%} & \shd \method (full) & \shd \textbf{85.1}{\tiny$\pm$0.8} & \shd \textbf{21.0}{\tiny$\pm$1.5} & \shd \textbf{90.3}{\tiny$\pm$0.4} & \shd \textbf{48.7}{\tiny$\pm$0.3} & \shd \textbf{61.29}{\tiny$\pm$0.41} \\
& \method{} w/o TR & 72.1{\tiny$\pm$0.7} & 10.3{\tiny$\pm$1.1} & 82.5{\tiny$\pm$0.4} & 41.2{\tiny$\pm$0.6} & 51.52{\tiny$\pm$0.25} \\
& \method{} w/o TR and on-policy & 73.5{\tiny$\pm$0.3} & 11.9{\tiny$\pm$0.4} & 80.1{\tiny$\pm$1.3} & 39.8{\tiny$\pm$0.9} & 51.32{\tiny$\pm$0.40} \\
& \method{} w/o on-policy & 83.3{\tiny$\pm$1.3} & 14.9{\tiny$\pm$1.0} & 89.7{\tiny$\pm$0.9} & 48.6{\tiny$\pm$2.6} & 59.12{\tiny$\pm$0.70} \\
\bottomrule
\end{tabular}
\end{table}
\renewcommand{\arraystretch}{1}

\begin{table}[h]
\caption{Truncation rate (\%): fraction of responses that exhaust the generation budget without producing an answer, per task and averaged, at 70\% and 80\% sparsity. $\dagger$/$\ddagger$ mark two/one seeds.}
\label{tab:app-truncation}
\centering\small
\setlength{\tabcolsep}{3.5pt}
\renewcommand{\arraystretch}{1.1}
\begin{tabular}{llrrrrr}
\toprule
Model & Method & MATH & LCB & GSM8K & IFEval & Avg \\
\midrule
\multirow{5}{*}{Qwen3-1.7B} & Dense & 4.8 & 2.0 & 1.1 & 4.7 & 3.1 \\
& ALPS (70\%) & 99.6 & 97.9 & 95.1 & 97.1 & 97.4 \\
& ALPS+training (70\%) & 85.5 & 100.0 & 83.0 & 96.6 & 91.3 \\
& \shd \method (70\%) & \shd 46.4 & \shd 96.1 & \shd 36.7 & \shd 80.8 & \shd 65.0 \\
& \shd \method (80\%) & \shd 97.3 & \shd 100.0 & \shd 98.6 & \shd 99.9 & \shd 98.9 \\
\midrule
\multirow{7}{*}{Qwen3-4B} & Dense & 3.1 & 2.5 & 0.9 & 2.0 & 2.1 \\
& ALPS (70\%) & 99.8 & 69.6 & 99.0 & 95.5 & 91.0 \\
& ALPS+training (70\%) & 23.1 & 71.6 & 7.3 & 52.6 & 38.7 \\
& \shd \method (70\%) & \shd 20.3 & \shd 67.0 & \shd 9.6 & \shd 46.0 & \shd 35.8 \\
& ALPS (80\%) & 99.6 & 93.9 & 99.8 & 92.4 & 96.4 \\
& ALPS+training (80\%) & 93.7 & 99.9 & 83.1 & 98.1 & 93.7 \\
& \shd \method (80\%) & \shd 51.8 & \shd 95.2 & \shd 39.6 & \shd 93.7 & \shd 70.1 \\
\midrule
\multirow{7}{*}{Qwen3-8B} & Dense & 3.7 & 2.9 & 1.0 & 2.2 & 2.4 \\
& ALPS (70\%)$^{\dagger}$ & 92.7 & 100.0 & 94.3 & 99.8 & 96.7 \\
& ALPS+training (70\%) & 17.5 & 58.3 & 8.0 & 38.4 & 30.6 \\
& \shd \method (70\%) & \shd 14.7 & \shd 54.1 & \shd 6.6 & \shd 31.7 & \shd 26.8 \\
& ALPS (80\%) & 95.1 & 99.9 & 98.7 & 84.5 & 94.5 \\
& ALPS+training (80\%) & 62.1 & 98.3 & 40.8 & 88.9 & 72.5 \\
& \shd \method (80\%) & \shd 40.6 & \shd 95.4 & \shd 28.0 & \shd 90.3 & \shd 63.6 \\
\bottomrule
\end{tabular}
\end{table}
\renewcommand{\arraystretch}{1}

\clearpage

\subsection{Effect of On-Policy Rollout Length}
\label{sec:appendix-rollout-length}

The main experiments use on-policy rollouts of at most 512 tokens for training efficiency.
Since reasoning models produce long generations, we repeat the experiments with 2{,}048-token rollouts for both \method and ALPS+training (NTP+KD+OPD).
The trust-region screening sequences of \method are extended to 2{,}048 tokens accordingly, and all other settings are unchanged.
\Cref{tab:app-rollout-length} compares the two rollout lengths.
With 2{,}048-token rollouts, \method continues to outperform ALPS+training at 60\% sparsity and above on all three models, and the two methods remain comparable at 50\%.
Extending the rollout length improves \method on Qwen3-1.7B and Qwen3-4B at every sparsity level, while its performance on Qwen3-8B is comparable at 50--70\% and improves at 80\%.
For Qwen3-1.7B at 70\% sparsity with 2{,}048-token rollouts, we additionally trained \method with three training seeds (42, 1, and 2), obtaining 38.73, 38.66, and 38.50 (mean 38.63); \Cref{tab:app-rollout-length} reports the run with seed 42, the training seed used for all other entries.

\begin{table}[h]
\caption{Effect of the on-policy rollout length (512 vs.\ 2{,}048 tokens) on the four-task average accuracy (\%), averaged over three evaluation seeds. ALPS+training uses the NTP+KD+OPD objective. ``Gap'' is \method minus ALPS+training.}
\label{tab:app-rollout-length}
\centering\small
\setlength{\tabcolsep}{4pt}
\begin{tabular}{llcccccc}
\toprule
& & \multicolumn{2}{c}{ALPS+training} & \multicolumn{2}{c}{\method} & \multicolumn{2}{c}{Gap} \\
\cmidrule(lr){3-4}\cmidrule(lr){5-6}\cmidrule(lr){7-8}
Model & Sparsity & 512 & 2{,}048 & 512 & 2{,}048 & 512 & 2{,}048 \\
\midrule
\multirow{4}{*}{Qwen3-1.7B} & 50\% & 58.56 & 59.58 & 56.38 & 58.75 & $-2.18$ & $-0.83$ \\
 & 60\% & 48.44 & 47.06 & 46.79 & 50.27 & $-1.65$ & $+3.21$ \\
 & 70\% & 21.51 & 28.37 & 33.67 & 38.73 & $+12.16$ & $+10.36$ \\
 & 80\% & -- & -- & 11.37 & 14.11 & -- & -- \\
\midrule
\multirow{4}{*}{Qwen3-4B} & 50\% & 73.77 & 74.35 & 74.03 & 75.92 & $+0.26$ & $+1.57$ \\
 & 60\% & 65.67 & 66.45 & 65.76 & 67.71 & $+0.09$ & $+1.26$ \\
 & 70\% & 49.36 & 48.62 & 53.44 & 56.15 & $+4.08$ & $+7.53$ \\
 & 80\% & 18.61 & 25.11 & 32.96 & 38.69 & $+14.35$ & $+13.58$ \\
\midrule
\multirow{4}{*}{Qwen3-8B} & 50\% & 76.66 & 77.44 & 77.90 & 78.40 & $+1.24$ & $+0.96$ \\
 & 60\% & 71.14 & 71.05 & 72.88 & 72.79 & $+1.74$ & $+1.74$ \\
 & 70\% & 57.29 & 59.03 & 61.29 & 61.04 & $+4.00$ & $+2.01$ \\
 & 80\% & 30.41 & 34.11 & 41.24 & 44.78 & $+10.83$ & $+10.67$ \\
\bottomrule
\end{tabular}
\end{table}

\subsection{Generation Length and Inference Cost}
\label{sec:appendix-cost}
Pruning is motivated by inference cost, but a sparse reasoning model that generates longer chains of thought can forfeit part of that saving. Table~\ref{tab:app-cost} reports the mean number of generated tokens per prompt and a first-order cost proxy, the token ratio relative to dense multiplied by the fraction of active weights. 
At 70\% sparsity, \method generates about $1.8\times$ (4B) and $1.6\times$ (8B) as many tokens as the dense model, so the per-prompt weight-multiply count is $0.47$--$0.55\times$ dense rather than the $0.3\times$ the sparsity alone would suggest; at 80\% the ratio is $0.43$--$0.49\times$.

\begin{table}[h]
\caption{Generation length and an inference-cost proxy on the reasoning benchmarks. ``Tokens'' is the mean number of generated tokens per prompt, averaged over MATH-500, LiveCodeBench, and GSM8K; ``ratio'' is relative to the dense model. The cost proxy multiplies the token ratio by the fraction of active weights, i.e., the relative number of weight-multiply operations per prompt; it ignores attention and KV-cache costs, which scale with length rather than sparsity, and so understates the cost of longer generations. $\dagger$/$\ddagger$: two/one seeds.}
\label{tab:app-cost}
\centering\small
\setlength{\tabcolsep}{4pt}
\begin{tabular}{llrrrrr}
\toprule
Model & Method & MATH & LCB & GSM8K & Tokens (ratio) & Cost proxy \\
\midrule
\multirow{5}{*}{Qwen3-4B}
& Dense & 3,940 & 14,186 & 1,753 & 6,626 (1.00$\times$) & 1.00$\times$ \\
& ALPS+training (70\%) & 7,652 & 26,809 & 3,269 & 12,577 (1.90$\times$) & 0.57$\times$ \\
& \shd \method (70\%) & \shd 7,217 & \shd 25,672 & \shd 3,372 & \shd 12,087 (1.82$\times$) & \shd 0.55$\times$ \\
& ALPS+training (80\%) & 15,797 & 32,739 & 7,456 & 18,664 (2.82$\times$) & 0.56$\times$ \\
& \shd \method (80\%) & \shd 11,326 & \shd 31,748 & \shd 5,348 & \shd 16,141 (2.44$\times$) & \shd 0.49$\times$ \\
\midrule
\multirow{5}{*}{Qwen3-8B}
& Dense & 4,523 & 14,513 & 1,959 & 6,998 (1.00$\times$) & 1.00$\times$ \\
& ALPS+training (70\%) & 6,544 & 24,027 & 3,173 & 11,248 (1.61$\times$) & 0.48$\times$ \\
& \shd \method (70\%) & \shd 6,257 & \shd 23,678 & \shd 2,759 & \shd 10,898 (1.56$\times$) & \shd 0.47$\times$ \\
& ALPS+training (80\%) & 12,250 & 32,380 & 5,645 & 16,758 (2.39$\times$) & 0.48$\times$ \\
& \shd \method (80\%) & \shd 9,514 & \shd 31,647 & \shd 4,379 & \shd 15,180 (2.17$\times$) & \shd 0.43$\times$ \\
\bottomrule
\end{tabular}
\end{table}

\newpage

\subsection{Wall-Clock Decoding Latency}
\label{sec:appendix-latency}

We integrate MACKO~\citep{macko2026macko}, an unstructured sparse matrix--vector kernel, into vLLM~0.10 and measure single-stream (batch size one) fp16 decoding of the Qwen3-8B \method models on one L40S. Dense and sparse models share the same engine, PagedAttention, and CUDA graphs. MACKO compresses a linear layer only when its density is at most 0.5; because \method allocates sparsity non-uniformly across layers, the number of compressed layers grows with the target sparsity (Table~\ref{tab:app-latency}), and the remaining layers run dense.

\begin{table}[h]
\caption{Single-stream decoding of Qwen3-8B \method models with MACKO on one L40S. Per-token speedup is the range over generation lengths of 512--8{,}192 tokens. Weight footprint counts the weights on the decode path (compressed layers in MACKO format, remaining layers dense).}
\label{tab:app-latency}
\centering\small
\begin{tabular}{lrrrr}
\toprule
 & 50\% & 60\% & 70\% & 80\% \\
\midrule
Compressed layers (of 144)      & 60 & 99 & 121 & 136 \\
Per-token speedup vs.\ dense    & 1.22--1.23$\times$ & 1.43--1.45$\times$ & 1.75--1.80$\times$ & 2.17--2.26$\times$ \\
Decode-path weights (GiB; dense 15.26) & 11.99 & 9.85 & 7.65 & 5.95 \\
\bottomrule
\end{tabular}
\end{table}

For reasoning models the per-token speedup is not the whole cost, because pruning changes the number of generated tokens. Table~\ref{tab:app-effective-speedup} combines the measured per-token latency with the average output length of the dense and sparse models on the reasoning benchmarks.

\begin{table}[h]
\caption{Effective decoding speedup of Qwen3-8B \method models over dense on the reasoning benchmarks: per-token speedup divided by the ratio of generated tokens (in parentheses).}
\label{tab:app-effective-speedup}
\centering\small
\begin{tabular}{lrrr}
\toprule
 & MATH-500 & GSM8K & LiveCodeBench \\
\midrule
50\% & 1.13--1.14$\times$ (1.08) & 1.18--1.20$\times$ (1.03) & 1.02--1.03$\times$ (1.19) \\
60\% & 1.25--1.27$\times$ (1.14) & 1.29--1.31$\times$ (1.10) & 1.07--1.09$\times$ (1.33) \\
70\% & 1.26--1.30$\times$ (1.38) & 1.24--1.28$\times$ (1.41) & 1.07--1.10$\times$ (1.63) \\
80\% & 1.03--1.08$\times$ (2.10) & 0.97--1.01$\times$ (2.24) & 1.00--1.04$\times$ (2.18) \\
\bottomrule
\end{tabular}
\end{table}

On the mathematical benchmarks the effective speedup peaks at 60--70\% sparsity ($1.24$--$1.31\times$), where the per-token gain outweighs the $1.1$--$1.4\times$ longer generations.

\subsection{On-Policy Signal During Training}
\label{sec:appendix-opkl-training}

\begin{figure}[h]
\centering
\includegraphics[height=2.2in]{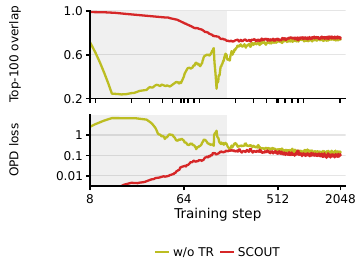}
\caption{Qwen3-8B, 70\%: top-100 next-token overlap with the dense model on the sparse model's own rollouts (top) and the on-policy distillation loss on those rollouts (bottom, log scale), per optimizer step on the training rollout cache; 8-step moving average; shaded: mask-growth phase.}
\label{fig:opd-stability-8b}
\end{figure}

Figure~\ref{fig:abl}(b) tracks the overlap between the sparse and dense models'
top-100 next-token sets and the on-policy distillation loss on the sparse model's
own rollouts during pruning.
Figure~\ref{fig:opd-stability-8b} shows the same behavior on Qwen3-8B:
without the trust region, the abrupt mask transition sharply degrades both statistics,
whereas \method changes them more gradually and maintains closer agreement with the dense model.

\subsection{Divergence on Fixed Text versus Own Rollouts}
\label{sec:appendix-klgap}
\begin{figure}[h]
\centering
\includegraphics[height=2.2in]{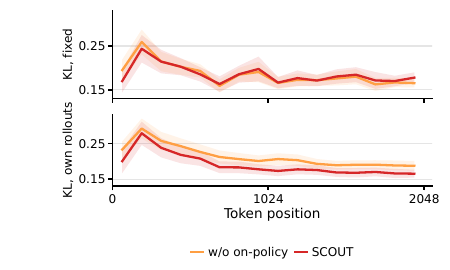}
\caption{Per-token $\mathrm{KL}(\dense\,\|\,\student)$ by position for the 70\% Qwen3-4B \method model and the model without on-policy information, on fixed OpenThoughts3 text (top) and on each model's own rollouts (bottom), over 30 held-out prompts; bands: SEM. The two models coincide on fixed text and separate only on their own rollouts; Figure~\ref{fig:abl}(c) in the main text shows the bottom panel.}
\label{fig:kl-split}
\end{figure}

Equation~\ref{eq:deployment-objective} asks the sparse model to match the dense model on the prefixes it generates itself, whereas the fixed-corpus terms of Equation~\ref{eq:recovery-objective} match it on text it did not generate. Figure~\ref{fig:kl-split} measures both quantities directly for the 70\% Qwen3-4B \method model and its ablation without on-policy information. We draw 30 prompts from OpenThoughts3 held out from training (prompts whose content overlaps the training set are excluded at selection time), and for each prompt compute the per-token $\mathrm{KL}(\dense(\cdot\mid h)\,\|\,\student(\cdot\mid h))$ at every position of (i) the dataset's own solution, cut to 2{,}048 tokens, and (ii) 16 rollouts of length 2{,}048 sampled from the sparse model under the evaluation decoding parameters. 

\method and the model without on-policy information are indistinguishable on fixed text ($0.185$ vs.\ $0.185$ per token). On their own rollouts, \method's divergence rises only to $0.191$ (paired gap $+0.006\pm0.007$, $t=0.8$), while the model without on-policy information rises to $0.213$ (gap $+0.029\pm0.006$, $t=4.9$). The fixed-corpus objective is therefore reached equally well with or without on-policy information, and the difference between the two models exists only on the states each actually visits during generation, which is the quantity the on-policy term is designed to optimize and the fixed-corpus terms cannot observe.

\begin{figure}[h]
\centering
\includegraphics[width=0.62\textwidth]{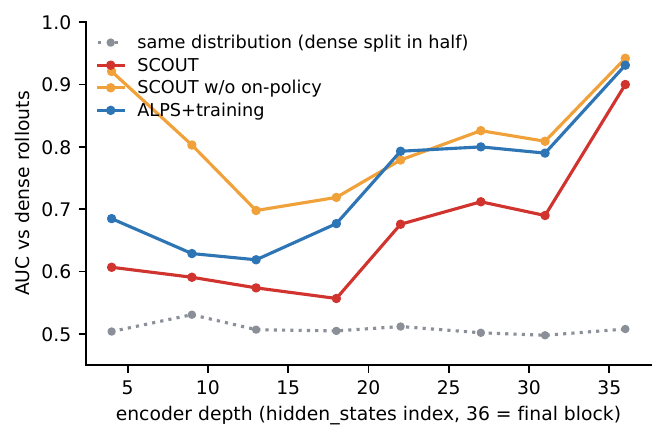}
\caption{Probe AUC against dense rollouts as a function of encoder depth, with the same-distribution floor (dense rollouts split in half within each prompt, refit per depth). The distinction between arms is largest at mid-depth and collapses at the final layers.}
\label{fig:probe-depth}
\end{figure}

\begin{figure}[p]
\centering
\includegraphics[width=\textwidth]{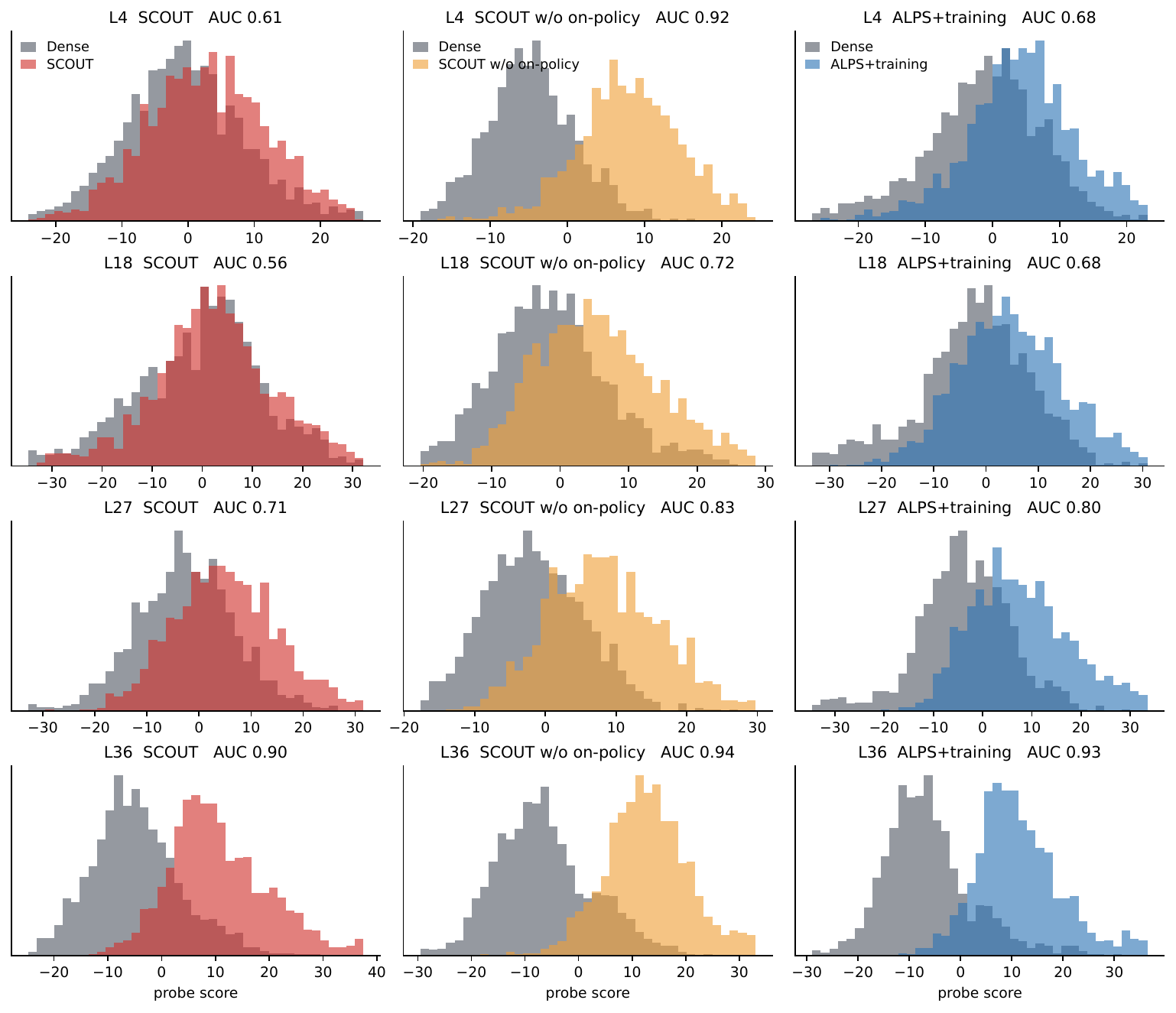}
\caption{Out-of-fold probe-score histograms at four representative depths (rows) for \method, \method without on-policy information, and the fully trained ALPS mask, each against the dense model's rollouts. Each panel has its own probe and its own axis; only the overlap within a panel is meaningful.}
\label{fig:probe-depth-hist}
\end{figure}

\paragraph{A second measurement: how far each policy has moved from dense.} The KL gap asks how well a model matches the dense model on the states it visits. A different question is how far the states themselves have moved: whether the sparse model's rollouts are distinguishable from the dense model's rollouts for the same prompts. We embed 2{,}048-token rollouts (8 per prompt, 30 prompts, sliced into seven windows each) with the dense model's hidden states, mean-pooled, and fit a logistic-regression probe to separate each sparse model's windows from the dense model's, with prompts held out by grouped five-fold cross-validation so the probe cannot exploit problem wording. The out-of-fold AUC is the measure; splitting the dense model's own rollouts in half within each prompt gives the same-distribution floor. Figure~\ref{fig:probe-depth} plots the AUC at every depth, Figure~\ref{fig:probe-depth-hist} the score distributions behind it, and Table~\ref{tab:app-probe-depth} the values;

\paragraph{Probe depth.} Because one forward pass yields every layer's hidden states, the probe is read at eight depths (4, 9, 13, 18, 22, 27, 31, 36) on the same rollouts, with the same windows, the same prompt-grouped cross-validation, and the floor refit at each depth. The separation between arms is a mid-depth phenomenon: it is largest around layer 18 and shrinks toward the final block, where final-layer states sit next to the output distribution and the fact that a model is pruned is decodable from almost any window.

\begin{table}[h]
\caption{Probe AUC above the same-distribution floor, by encoder depth (Qwen3-4B, 70\%, 30 held-out prompts). The floor is refit per depth. }
\label{tab:app-probe-depth}
\centering\small
\begin{tabular}{rrrrr}
\toprule
Layer & \method & \method\ w/o on-policy & ALPS+training & Floor \\
\midrule
4  & $+0.103$ & $+0.417$ & $+0.181$ & 0.504 \\
9  & $+0.060$ & $+0.272$ & $+0.098$ & 0.531 \\
13 & $+0.067$ & $+0.191$ & $+0.112$ & 0.507 \\
18 & $\mathbf{+0.052}$ & $+0.214$ & $+0.172$ & 0.505 \\
22 & $+0.164$ & $+0.267$ & $+0.281$ & 0.512 \\
27 & $+0.210$ & $+0.324$ & $+0.298$ & 0.502 \\
31 & $+0.192$ & $+0.311$ & $+0.292$ & 0.498 \\
36 & $+0.392$ & $+0.434$ & $+0.423$ & 0.508 \\
\bottomrule
\end{tabular}
\end{table}

\clearpage
\section{Theoretical Analysis of Saliency Score}
\label{sec:appendix-saliency}

In this section, we provide full theoretical analysis justifying the use of the saliency score for our problem setting.
\subsection{Setup}
Throughout \Cref{sec:appendix-saliency}, we denote $F_t (\theta) := \operatorname{KL}_{\mu^{Q_{t-1}}} (P \,\|\, Q_\theta )$.
As in \Cref{sec:method}, $\widetilde{\theta}_t$ is the weight after applying $S_{\text{proj}}$ Adam updates at iteration $t$.
For a mask $m \in \{0,1\}^d$, define $\Delta_m := \widetilde{\theta}_t \odot m - \widetilde{\theta}_t = - \widetilde{\theta}_t \odot (\mathbf{1}_d - m)$.
For our analysis, the following assumption is used.
\begin{assumption}[Smoothness]\label{appendix-saliency:assumption-smoothness}
    $F_t$ is differentiable and $L$-smooth on the line segment $\{\widetilde{\theta}_t +s \Delta_m : s \in [0,1]\}$.
\end{assumption}

\subsection{Lemmas}
\begin{lemma}[First-order expansion]\label{lemma:first-order-expansion}
    Under Assumption~\ref{appendix-saliency:assumption-smoothness},
    \begin{equation}
        \left| F_t (\widetilde{\theta}_t \odot m) - F_t (\widetilde{\theta}_t) - \langle \nabla F_t (\widetilde{\theta}_t), \Delta_m \rangle \right| \leq \frac{L}{2} \sum_{i: m_i = 0} \widetilde{\theta}_{t,i}^2
    \end{equation}
\end{lemma}
\begin{proof}
    Let $x = \widetilde{\theta}_t$ and $y = \widetilde{\theta}_t \odot m = x + \Delta_m$.
    Applying the fundamental theorem of calculus to $s \mapsto F_t(x + s\Delta_m)$ gives
    \begin{equation}
        F_t(y) - F_t(x) = \int_0^1 \big\langle \nabla F_t(x + s\Delta_m),\, \Delta_m \big\rangle \, ds .
    \end{equation}
    Subtracting $\langle \nabla F_t(x), \Delta_m \rangle = \int_0^1 \langle \nabla F_t(x), \Delta_m \rangle \, ds$ from both sides, we have
    \begin{equation}
        F_t(y) - F_t(x) - \langle \nabla F_t(x), \Delta_m \rangle
        = \int_0^1 \big\langle \nabla F_t(x + s\Delta_m) - \nabla F_t(x),\, \Delta_m \big\rangle \, ds .
    \end{equation}
    By the Cauchy--Schwarz inequality and Assumption~\ref{appendix-saliency:assumption-smoothness},
    \begin{equation}
        \big| \big\langle \nabla F_t(x + s\Delta_m) - \nabla F_t(x),\, \Delta_m \big\rangle \big|
        \le \| \nabla F_t(x + s\Delta_m) - \nabla F_t(x) \| \, \| \Delta_m \|
        \le L s \, \| \Delta_m \|^2 .
    \end{equation}
    Integrating over $s \in [0,1]$ yields the bound $\tfrac{L}{2}\|\Delta_m\|^2$.
    By definition of $\Delta_m$, $\|\Delta_m\|^2 = \sum_{i: m_i = 0} \widetilde{\theta}_{t,i}^{\,2}$ and we have the desired inequality.
\end{proof}

The Adam optimizer maintains the second-moment state
\begin{equation}\label{eq:adam-secondmoment}
    v_\tau = \beta_2 v_{\tau-1} + (1-\beta_2) g_\tau^2, \quad v_0 = 0
\end{equation}
where $g_\tau$ is the stochastic gradient of the weight update objective in \Cref{eq:recovery-objective} and $\beta_2 \in (0,1)$.
For Adam optimizer update, bias-corrected version of $v_t$, $\hat{v}_t := v_t / (1-\beta_2^\tau)$ is used.

\begin{lemma}[Unrolled second-moment]\label{lemma:unrolled-second-moment}
    For every $\tau \geq 1$,
    \begin{equation}
        v_\tau = \sum_{i=1}^{\tau} \alpha_{\tau,i}\, g_i^2, \qquad
        \alpha_{\tau,i} := (1 - \beta_2)\, \beta_2^{\,\tau - i}.
    \end{equation}
\end{lemma}
\begin{proof}
    The proof uses mathematical induction over $\tau$.
    For $\tau = 1$, $v_1 = (1-\beta_2) g_1^2 = \alpha_{1,1} g_1^2$ by \Cref{eq:adam-secondmoment}.
    Assume the claim holds for $\tau - 1$.
    Then
    \begin{equation}
        v_\tau = \beta_2 \sum_{i=1}^{\tau-1} (1-\beta_2)\beta_2^{\,\tau-1-i} g_i^2 + (1-\beta_2) g_\tau^2
        = \sum_{i=1}^{\tau} (1-\beta_2)\beta_2^{\,\tau-i} g_i^2 .
    \end{equation}
    Therefore the claim also holds for $\tau$.
\end{proof}

We also denote $A_\tau := \sum_{i=1}^{\tau} \alpha_{\tau,i} = 1 - \beta_2^{\,\tau}$ and define the normalized exponential moving average of a sequence $(x_i)_{i \leq \tau}$ as
\begin{equation}
    \operatorname{EMA}_\tau(x) := \sum_{i=1}^{\tau} w_{\tau,i}\, x_i, \qquad w_{\tau,i} := \frac{\alpha_{\tau,i}}{A_\tau}.
\end{equation}
Note that the weights satisfy $w_{\tau, i} \geq 0$ and $\sum_{i=1}^\tau w_{\tau, i} = 1$.
By Lemma~\ref{lemma:unrolled-second-moment}, $\operatorname{EMA}_\tau (g^2) = v_\tau / A_\tau = \hat{v}_\tau$.
We write $v_t$ and $A_t$ as the values at the end of iteration $t$.
We also define the gradient estimation error as $e_t := \nabla F_t (\widetilde{\theta}_t) - \hat{g}_t$ where $\hat{g}_t := \operatorname{EMA}_{\tau_t} (g)$.

\begin{lemma}\label{lemma:weighted-jensen}
    For $w_1, w_2, \ldots, w_n \geq 0$ such that $\sum_{i=1}^n w_i = 1$ and $x_1, x_2, \ldots, x_n \in \mathbb{R}$,
    \begin{equation}
        \left| \sum_{i=1}^n w_i x_i \right| \leq \sum_{i=1} w_i |x_i| \leq \sqrt{\sum_{i=1}^n w_i x_i^2}
    \end{equation} 
\end{lemma}
\begin{proof}
    The first inequality holds by the triangle inequality.
    The second inequality is the direct consequence of applying Jensen's inequality for the concave function $x \mapsto \sqrt{x}$.
\end{proof}

Applying Lemma~\ref{lemma:weighted-jensen} gives
\begin{equation}\label{eq:ema-jensen}
    |\hat{g}_{t,i}| = |\operatorname{EMA} (g_i)| \leq \sqrt{\operatorname{EMA}_{\tau_t}. (g_i^2)} = \sqrt{\hat{v}_{t,i}} = A_t^{-1/2} \sqrt{v_{t,i}}
\end{equation}
for every $i$.

\subsection{Main Results}
Define the saliency score of coordinate $i$ at iteration $t$ as
\begin{equation}
    s_{t,i} := |\widetilde{\theta}_{t,i}| \sqrt{v_{t,i}}.
\end{equation}

\begin{theorem}\label{theorem:saliency-bound}
    Under Assumption~\ref{appendix-saliency:assumption-smoothness}, for every mask $m$,
    \begin{equation}
        \big| F_t(\widetilde{\theta}_t \odot m) - F_t(\widetilde{\theta}_t) \big| \leq
        \underbrace{A_t^{-1/2} \sum_{i : m_i = 0} s_{t,i}}_{\text{saliency term}}
        + \underbrace{\big| \big\langle e_t,\, \widetilde{\theta}_t \odot (\mathbf{1} - m) \big\rangle \big|}_{\text{gradient-estimation error}}
        + \underbrace{\frac{L}{2} \sum_{i : m_i = 0} \widetilde{\theta}_{t,i}^{\,2}}_{\text{second-order remainder}} .
    \end{equation}
\end{theorem}
\begin{proof}
    By Lemma~\ref{lemma:first-order-expansion} and the triangle inequality,
    \begin{equation}
        \big| F_t(\widetilde{\theta}_t \odot m) - F_t(\widetilde{\theta}_t) \big| \le \big| \langle \nabla F_t(\widetilde{\theta}_t), \Delta_m \rangle \big| + \frac{L}{2} \sum_{i : m_i = 0} \widetilde{\theta}_{t,i}^{\,2}.
    \end{equation}
    Substituting $\nabla F_t(\widetilde{\theta}_t) = \hat g_t + e_t$ and $\Delta_m = -\widetilde{\theta}_t \odot (\mathbf{1} - m)$ into the term $\langle \nabla F_t(\widetilde{\theta}_t), \Delta_m \rangle$ and using the triangle inequality, we have
    \begin{equation}
        \big| \langle \nabla F_t(\widetilde{\theta}_t), \Delta_m \rangle \big| \le \big| \langle \hat g_t,\, \widetilde{\theta}_t \odot (\mathbf{1} - m) \rangle \big| + \big| \langle e_t,\, \widetilde{\theta}_t \odot (\mathbf{1} - m) \rangle \big| .
    \end{equation}
    For the first term, by the triangle inequality and \Cref{eq:ema-jensen},
    \begin{equation}
        \big| \langle \hat g_t,\, \widetilde{\theta}_t \odot (\mathbf{1} - m) \rangle \big| = \Big| \sum_{i : m_i = 0} \widetilde{\theta}_{t,i}\, \hat g_{t,i} \Big|
        \leq \sum_{i : m_i = 0} |\widetilde{\theta}_{t,i}|\, |\hat g_{t,i}| \leq A_t^{-1/2} \sum_{i : m_i = 0} |\widetilde{\theta}_{t,i}| \sqrt{v_{t,i}} ,
    \end{equation}
    Combining the three bounds proves the desired inequality.
\end{proof}
This theorem is the full version of \Cref{eq:saliency-score} in \Cref{sec:method} including gradient-estimation error term and second-order remainder term.
Note that the factor $A_t^{-1/2}$ in Theorem~\ref{theorem:saliency-bound} is expressed as ``$\lesssim$'' in \Cref{eq:saliency-score}.
As $A_t^{-1/2}$ is the same for all coordinates, it does not affect the ordering of coordinates by $s_{t,i}$.      %
\section{Distributional Locality of Trust-Region Mask Updates}
\label{sec:appendix-locality}

This section makes precise the intuition behind placing the trust region of Section~\ref{sec:method} on the change in the model's predictive distribution rather than on the number of changed mask entries. The statements are meant to justify the \emph{form} of the constraint, not to serve as numerical guarantees: as in trust-region policy optimization~\citep{schulman2015trpo}, the bounds are loose at the radius and horizon used in practice, and $\delta$ is treated as a hyperparameter. Two facts are established. First, no bound on the fraction of changed mask entries can control the change in the output distribution (a single weight can move it arbitrarily), so a constraint in parameter space would not be meaningful. Second, a bound on the conditional KL between consecutive models does control the shift of the rollout distribution that the training objective is defined on, with a dependence on the generation horizon that indicates where such control matters most.

Throughout this subsection, total variation distance between distributions $R$
and $S$ on a common space is
$D_{\mathrm{TV}}(R,S)=\frac{1}{2}\|R-S\|_1=\sup_A|R(A)-S(A)|$.

\paragraph{Mask distance does not control distribution shift.}

There is no model-independent function $f(\kappa)\rightarrow0$ as
$\kappa\rightarrow0$ such that changing at most a $\kappa$-fraction of support
coordinates guarantees
\begin{equation}
D_{\mathrm{TV}}\left(
\student_{\weights,\mask}(\cdot\mid h),
\student_{\weights,\mask'}(\cdot\mid h)
\right)
\le f(\kappa)
\end{equation}
uniformly over parameters, prefixes, and masks. Consider a softmax network with $d$ prunable scalar coordinates and at least two output classes. Choose one active coordinate whose contribution changes one output logit by $M$, while all other changed coordinates have zero contribution. Removing this coordinate changes the output distribution from arbitrarily close to a point mass as $M\rightarrow\infty$ to a fixed non-degenerate distribution. Hence the total-variation change is bounded below by a positive constant independent of $d$, even though the changed support fraction is only $1/d\rightarrow0$.

Conversely, changing a coordinate with an arbitrarily small contribution to all output logits induces an arbitrarily small change in the softmax distribution by continuity. Therefore, no model-independent function of support Hamming distance alone can uniformly control the change in the output distribution. This construction is generic and does not require pruning the language-model output head.

\paragraph{Notation.} Let $Q_t^-$ denote the sparse model immediately before the mask transition at projection event $t$ and $Q$ a candidate after it. For a prompt $x$, write $Q(\tau\mid x)$ for the distribution over length-$H$ rollouts $\tau=(h_1,\dots,h_H)$ and $\mu^Q$ for the prefix occupancy it induces (the average over positions $i\le H$ of the law of $h_i$). The population conditional KL between the two models on the pre-transition occupancy is
\begin{equation}
D_t^{\mathrm{func}}(Q):=\expect_{x\sim\mathcal D_{\mathrm{prompt}}}\,\expect_{h\sim\mu^{Q_t^-}}\!\left[D_{\mathrm{KL}}\!\left(Q_t^-(\cdot\mid h)\,\|\,Q(\cdot\mid h)\right)\right],
\label{eq:dfunc}
\end{equation}
which the screened quantity $\widehat D_t(k)$ of Equation~\ref{eq:empirical-kl} approximates on the screening set $\mathcal C_t$ drawn from the current rollout cache.

\begin{proposition}[Conditional KL controls rollout shift]
\label{prop:trajectory-control}
For two autoregressive models $Q_t^-$ and $Q$ over horizon $H$,
\begin{equation}
\expect_{x\sim\mathcal D_{\mathrm{prompt}}}
\KL\left(
Q_t^-(\tau\mid x)
\;\|\;
Q(\tau\mid x)
\right)
=
H\,D_t^{\mathrm{func}}(Q).
\label{eq:trajectory-kl-chain}
\end{equation}
Consequently, if $D_t^{\mathrm{func}}(Q)\le\delta$, their corresponding
prefix occupancies satisfy
\begin{equation}
D_{\mathrm{TV}}\left(
\mu^{Q_t^-},
\mu^Q
\right)
\le
\sqrt{\frac{H\delta}{2}},
\label{eq:occupancy-tv-control}
\end{equation}
where $D_{\mathrm{TV}}$ denotes total variation distance.
\end{proposition}

The equality follows from the autoregressive KL chain rule, so the conditional
KL screened by SCOUT controls the shift of the rollout distribution that defines
the local objective. The upper bound grows with the generation horizon $H$:
under a fixed conditional-KL radius, the guarantee on rollout locality becomes
weaker for longer generations, and maintaining a fixed bound on rollout shift as
$H$ grows would require $\delta=O(1/H)$.

\paragraph{Proof of Proposition~\ref{prop:trajectory-control}.}

For each prompt $x$, the autoregressive KL chain rule gives
\begin{equation}
\KL\left(
Q_t^-(\tau\mid x)
\;\|\;
Q(\tau\mid x)
\right)
=
\sum_{i=1}^{H}
\expect_{h_i\sim Q_t^-}
\left[
\KL\left(
Q_t^-(\cdot\mid h_i)
\;\|\;
Q(\cdot\mid h_i)
\right)
\right].
\label{eq:appendix-trajectory-kl}
\end{equation}
Averaging over $x\sim\mathcal D_{\mathrm{prompt}}$ and using the definition of the token-averaged pre-projection occupancy yields
\begin{equation}
\expect_{x\sim\mathcal D_{\mathrm{prompt}}}
\KL\left(
Q_t^-(\tau\mid x)
\;\|\;
Q(\tau\mid x)
\right)
=
H\,D_t^{\mathrm{func}}(Q),
\end{equation}
which proves Equation~\ref{eq:trajectory-kl-chain}.

For each prompt, Pinsker's inequality implies
\begin{equation}
D_{\mathrm{TV}}\left(
Q_t^-(\tau\mid x),
Q(\tau\mid x)
\right)
\le
\sqrt{
\frac{1}{2}
\KL\left(
Q_t^-(\tau\mid x)
\;\|\;
Q(\tau\mid x)
\right)
}.
\end{equation}
Taking the prompt expectation and applying Jensen's inequality gives the
trajectory-level bound
\begin{equation}
\expect_{x\sim\mathcal D_{\mathrm{prompt}}}
D_{\mathrm{TV}}\left(
Q_t^-(\tau\mid x),
Q(\tau\mid x)
\right)
\le
\sqrt{\frac{H\delta}{2}}
\label{eq:trajectory-tv-control}
\end{equation}
whenever $D_t^{\mathrm{func}}(Q)\le\delta$.

Finally, for each position $i$, the prefix law is a marginal of the trajectory law. Total variation contracts under marginalization, and the occupancy $\mu^Q$ is an average of these prefix marginals. Convexity of total variation under averaging therefore yields Equation~\ref{eq:occupancy-tv-control}.

\paragraph{Derivation of the transition-shift bound.}

If $0\le\ell(Q;h)\le L_{\max}$ and
$D_t^{\mathrm{func}}(Q)\le\delta$, the variational characterization of total
variation and Equation~\ref{eq:occupancy-tv-control} give
\begin{equation}
\left|J_{\mu^Q}(Q)-J_{\mu^{Q_t^-}}(Q)\right|
\le
L_{\max}D_{\mathrm{TV}}\left(\mu^Q,\mu^{Q_t^-}\right)
\le
L_{\max}\sqrt{\frac{H\delta}{2}},
\label{eq:transition-shift-bound}
\end{equation}
where $\ell(Q;h)=\KL(\dense(\cdot\mid h)\|Q(\cdot\mid h))$ is the per-prefix
conditional loss and $J_\rho(Q):=\expect_{h\sim\rho}\,\ell(Q;h)$ is the on-policy objective of Equation~\ref{eq:population-opd} evaluated on the prefix distribution $\rho$.

\begin{proposition}[KL controls next-token events on the screening set]
\label{prop:event-control}
At a projection event, let $Q_t^{(k_t^\star)}$ denote the accepted candidate and
define $D_t(h)=\KL(Q_t^-(\cdot\mid h)\|Q_t^{(k_t^\star)}(\cdot\mid h))$ for
each $h\in\mathcal C_t$. For every next-token event $E\subseteq\mathcal V$,
\[
\left|
Q_t^{(k_t^\star)}(E\mid h)-Q_t^-(E\mid h)
\right|
\le
\sqrt{\frac{D_t(h)}{2}}.
\]
Consequently, if
$|\mathcal C_t|^{-1}\sum_{h\in\mathcal C_t}D_t(h)\le\delta$, then
\[
\frac{1}{|\mathcal C_t|}\sum_{h\in\mathcal C_t}
\sup_{E\subseteq\mathcal V}
\left|
Q_t^{(k_t^\star)}(E\mid h)-Q_t^-(E\mid h)
\right|
\le
\sqrt{\frac{\delta}{2}}.
\label{eq:event-control-average}
\]
\end{proposition}

\paragraph{Proof of Proposition~\ref{prop:event-control}.}

For a fixed prefix $h$ and event $E\subseteq\mathcal V$, coarse-grain the vocabulary through the deterministic map

$$
\mathcal V\rightarrow\{E,E^c\}.
$$

By data processing,
\begin{align}
D_t(h)
&\ge
\KL\left(
\operatorname{Ber}\left(Q_t^-(E\mid h)\right)
\;\|\;
\operatorname{Ber}\left(
Q_t^{(k_t^\star)}(E\mid h)
\right)
\right).
\end{align}
Pinsker's inequality then gives
\begin{align}
\left|
Q_t^{(k_t^\star)}(E\mid h)
-
Q_t^-(E\mid h)
\right|
&\le
D_{\mathrm{TV}}\left(
Q_t^-(\cdot\mid h),
Q_t^{(k_t^\star)}(\cdot\mid h)
\right) \\
&\le
\sqrt{\frac{D_t(h)}{2}}.
\end{align}
Taking the supremum over $E$, averaging over $\mathcal C_t$, and applying Jensen's inequality to the square root yields the second inequality in Proposition~\ref{prop:event-control}. This is a deterministic statement on the finite screening set and does not require $\mathcal C_t$ to be an i.i.d. sample from a population.

\clearpage
\section{Convergence Analysis}\label{appendix:convergence-analysis}
\subsection{Setup}
In this section, we give full convergence analysis of the SCOUT method.
We first define several notations.
Here, we denote $w := \theta \odot m$ and set $w$ as optimization variable.
Also, the sparse model with weight $w := \theta \odot m$ will be written as $Q_w := Q_{\theta, m}$.
The training objective is set to the OPD loss term $\mathcal{L}_{\mathrm{OPD}}$, without considering the $\mathcal{L}_{\mathrm{NTP}}$ and $\mathcal{L}_{\mathrm{KD}}$.
Defining $\mu^t$ as the prefix distribution of the sparse model used in step $t$ to define $\mathcal{L}_t := \mathcal{L}_{\mathrm{OPD}, t}$ (index $t$ added to reflect time-varying objective),
we can write $\mathcal{L}_{t} (w) := \mathbb{E}_{h \sim \mu^t} \ell (w;h)$ where $\ell (w;h) := \KL\left( P(\cdot\mid h) \,\middle\|\, Q_{w}(\cdot\mid h) \right)$.

For simplicity, we assume that the loss is trained with gradient descent with step size $\eta >0$.
Therefore, at each update step $t$, $\tilde{\theta}_{t+1} = \theta_t \odot m_t - \eta \nabla \mathcal{L}_t (\theta_t \odot m_t)$, $\theta_{t+1} = \tilde{\theta}_{t+1} \odot m_{t+1}$.
Since we use $w$ instead of $\theta$ and $m$, we denote $w_t := \theta_t \odot m_t = \tilde{\theta}_{t} \odot m_t$ and $\tilde{w}_{t+1} := \tilde{\theta}_{t+1} \odot m_t$ when describing weight update.

For measuring convergence progress for sparsity constrained optimization problem, we resort to support-stationarity proposed in \citet{beck2013sparsity}, defined as follows.
\begin{definition}[support-stationarity]
    Let $\mathcal{L}$ be differentiable, $S \subseteq \{1, \ldots, d\}$ with $|S| \leq K$, and $w \in \mathbb{R}^d$ with $\operatorname{supp}(w) := \{i: 1 \leq i \leq d, w_i \neq 0 \} \subseteq S$.
    Then $w$ is \emph{$S$-stationary} for $\mathcal{L}$ if $\nabla_S \mathcal{L} (w) := \nabla \mathcal{L}(w) \odot \mathbf{1}_S = 0$ where $\mathbf{1}_S \in \{0,1\}^d$ is an indicator function of the set $S$.
\end{definition}
In the subsequent analysis, we denote $g_t := \nabla_{m_t} \mathcal{L}_t (w_t)$ where $m_t$ is the pruning mask at step $t$ and show that $g_t$ gets small, converging to the neighborhood of support-stationary point.

Let $\mathcal{W} \subseteq \mathbb{R}^d$ be an open convex set containing all iterates $w_t$ and $\tilde{w}_t$.
The following assumptions are required on $\mathcal{W}$ only.
\begin{assumption}[Smoothness of training objective]\label{assumption1:smoothness}
    $\ell(\cdot;h)$, for any prefix $h$, is $L$-smooth on $\mathcal{W}$.
    Consequently $\mathcal{L}_t$ is $L$-smooth on $\mathcal{W}$ for every $t$.
\end{assumption}

\begin{assumption}[Relation between distributions induced by dense and sparse models]\label{assumption2:distribution-condition}
    For distribution $P(\cdot | h)$ induced by dense model and $Q_w(\cdot | h)$ induced by sparse model, both conditioned on the prefix $h$,
    they satisfy $P(y | h) \leq R Q_w (y | h)$ for some constant $R > 0$ and any $y \in \mathcal{V}$ and $w \in \mathcal{W}$.
\end{assumption}

\begin{assumption}[Bound of loss and its gradient]\label{assumption3:bounded-loss-gradient}
    For every $w \in \mathcal{W}$ and prefixes $h$, we have $0 \leq \ell (w;h) \leq B$ and $\|\nabla_w \ell (w;h) \| \leq G$ for some constant $B, G > 0$.
\end{assumption}

\subsection{Lemmas.}
\begin{lemma}[Descent Lemma]\label{lemma:descent-lemma}
    Under Assumption \ref{assumption1:smoothness}, if $\eta \leq 1/L$, then for every $t$,
    \begin{equation}
        \mathcal{L}_{t} (\tilde{w}_{t+1}) \leq \mathcal{L}_{t} (w_t) - \frac{\eta}{2} \|g_t\|^2
    \end{equation}
\end{lemma}
\begin{proof}
    From $L$-smoothness of $\mathcal{L}_t$, for any $x, y \in \mathcal{W}$, we have
    \begin{equation}
        \mathcal{L}_t (y) \leq \mathcal{L}_t (x) + \langle \nabla \mathcal{L}_t (x), y - x \rangle + \frac{L}{2} \| y - x \|^2.
        \label{eq:smoothness}
    \end{equation}
    Also, observe that
    \begin{equation}
        \tilde{w}_{t+1} - w_t = (\tilde{\theta}_{t+1} - \theta_t) \odot m_t = -\eta (\nabla \mathcal{L}_t (w_t) \odot m_t) = -\eta g_t
    \end{equation}
    and $\langle \nabla \mathcal{L}_t (w_t), g_t \rangle = \| g_t \|^2$.
    Plugging $y=\tilde{w}_{t+1}$ and $x=w_t$ to \Cref{eq:smoothness}, we have
    \begin{align*}
        \mathcal{L}_{t} (\tilde{w}_{t+1}) &\leq \mathcal{L}_{t} (w_t) + \langle \nabla \mathcal{L}_t (w_t), \tilde{w}_{t+1} - w_t \rangle + \frac{L}{2} \| \tilde{w}_{t+1} - w_t \|^2\\
                                          &= \mathcal{L}_{t} (w_t) + \left( -\eta + \frac{L \eta^2}{2} \right) \|g_t\|^2\\
                                          &\leq \mathcal{L}_{t} (w_t) - \frac{\eta}{2} \|g_t\|^2
    \end{align*}
    which is the desired result.
\end{proof}

\begin{lemma}[Cross-entropy change between adjacent sparse models]\label{lemma:cross-entropy-bound}
    Let $Q$ and $Q^\prime$ be two distributions on the finite set $\mathcal{V}$ with $Q(y) > 0$ and $Q^\prime (y) > 0$ for all $y \in \mathcal{V}$.
    Let $T$ be a distribution on $\mathcal{V}$ with $T(y) \leq R Q(y)$ for all $y \in \mathcal{V}$ for some $R > 0$.
    Denote the cross entropy between two distributions $P$ and $Q$ on $\mathcal{V}$ as $H_{\mathrm{CE}} (P, Q) := - \sum_{y \in \mathcal{V}} P(y) \log Q(y)$.
    Then the following inequality holds.
    \begin{equation}
        H_{\mathrm{CE}} (T, Q^\prime) - H_{\mathrm{CE}} (T, Q) \leq R \left( \KL (Q \| Q^\prime) + \sqrt{\frac{1}{2} \KL(Q \| Q^\prime)} \right)
    \end{equation}
\end{lemma}
\begin{proof}
    Write $r(y) := \log \frac{Q(y)}{Q^\prime (y)}$.
    Then $H_{\mathrm{CE}} (T, Q^\prime) - H_{\mathrm{CE}} (T, Q) = \sum_{y \in \mathcal{V}} T(y) r(y)$.
    Drop the terms where $r(y) < 0$ and denoting $a_{+} := \max (a, 0)$, we have
    \begin{equation}
        \sum_{y \in \mathcal{V}} T(y) r(y) \leq \sum_{y \in \mathcal{V}} T(y) (r(y))_{+} \leq R \sum_{y \in \mathcal{V}} Q(y) (r(y))_{+} = R \mathbb{E}_Q r_{+}.
    \end{equation}
    Now since $r_+ = r + (-r)_+$, $\mathbb{E}_Q r_{+} = \mathbb{E}_Q r + \mathbb{E}_Q (-r)_+$.
    Observe that $\mathbb{E}_Q r = \KL (Q \| Q^\prime)$ by definition.
    Also, since $\log x \leq x - 1$, we have $(-r)_+ = \left( \log Q^\prime/ Q \right)_+ \leq \left(Q^\prime / Q - 1\right)_+$.
    Hence,
    \begin{align*}
        \mathbb{E}_Q r_+ &\leq \KL (Q \| Q^\prime) + \sum_{y \in \mathcal{V}} Q(y) \left(\frac{Q^\prime(y)}{Q(y)} - 1\right)_+\\
                         &= \KL (Q \| Q^\prime) + \sum_{y: Q^\prime(y) > Q(y)} (Q^\prime (y) - Q(y))\\
                         &= \KL (Q \| Q^\prime) + D_{\mathrm{TV}} (Q, Q^\prime)
    \end{align*}
    where $D_{\mathrm{TV}} (P, Q) := \frac{1}{2} \sum_h |P(h) - Q(h)|$ denotes the total variation (TV) distance between two discrete probability distributions $P$ and $Q$.
    Note that the last equality holds because $\sum_{y \in \mathcal{V}} (Q^\prime(y) - Q(y)) = 0$, so $\sum_{y: Q^\prime(y) > Q(y)} (Q^\prime (y) - Q(y)) = \frac{1}{2} \sum_{y \in \mathcal{V}} |Q^\prime(y) - Q(y)|$.
    Now by Pinsker's inequality $D_{\mathrm{TV}} (Q, Q^\prime) \leq \sqrt{\frac{1}{2} \KL (Q \| Q^\prime)}$, we have the final result.
\end{proof}

\begin{corollary}[Bound on the difference of OPD loss term during update]\label{cor:opd_loss_trust_region_bound}
    Define $\psi(\delta) := R (\delta + \sqrt{\delta/2})$.
    With Assumption \ref{assumption2:distribution-condition}, we have $\mathcal{L}_t (w_{t+1}) - \mathcal{L}_t (\tilde{w}_{t+1}) \leq \psi(\delta)$.
\end{corollary}
\begin{proof}
    We can rewrite KL divergence defining the OPD loss as $\KL (P(\cdot | h) \| Q_{\theta, m} (\cdot | h)) = H_{\mathrm{CE}} (P(\cdot | h), Q_{\theta, m} (\cdot | h)) - H(P(\cdot | h))$.
    Write $Q_{\tilde{w}_{t+1}} := Q_{\tilde{\theta}_{t+1}, m_t}$ and $Q_{w_{t+1}} := Q_{\theta_{t+1}, m_{t+1}}$, then by Lemma \ref{lemma:cross-entropy-bound}, we have
    \begin{align*}
        &\KL (P(\cdot | h) \| Q_{w_{t+1}} (\cdot | h)) - \KL (P(\cdot | h) \| Q_{\tilde{w}_{t+1}} (\cdot | h))\\
        ={ }& H_{\mathrm{CE}} (P(\cdot | h), Q_{w_{t+1}} (\cdot | h)) - H_{\mathrm{CE}} (P(\cdot | h), Q_{\tilde{w}_{t+1}} (\cdot | h))\\
        \leq{ }& R \left(\operatorname{KL}_h + \sqrt{\frac{\operatorname{KL}_h}{2}} \right)
    \end{align*}
    where $\operatorname{KL}_h := \KL(Q_{\tilde{w}_{t+1}} \| Q_{w_{t+1}})$.
    Taking expectation over $h$, $\mathbb{E}_h \operatorname{KL}_h \leq \delta$ by the trust region condition, which is imposed on the mask transition from $\tilde{w}_{t+1}$ to $w_{t+1}$ with the weights held fixed (\Cref{eq:empirical-kl}).
    Also, by applying Jensen's inequality for concave function $x \mapsto \sqrt{x}$, we have $\mathbb{E}_h \sqrt{\frac{\operatorname{KL}_h}{2}} \leq \sqrt{\mathbb{E}_h \operatorname{KL}_h / 2} \leq \sqrt{\delta / 2}$.
\end{proof}

\begin{lemma}[Change of measure]\label{lemma:change-of-measure}
    Let $P$, $Q$ be distributions on a countable set and $f$ a function on it.
    If $f$ is scalar with $\sup f - \inf f \leq B$ then $|\mathbb{E}_P f - \mathbb{E}_Q f| \leq B D_{\mathrm{TV}} (P, Q)$.
    If $f$ is vector-valued with $\| f \| \leq G$ then $\|\mathbb{E}_P f - \mathbb{E}_Q f\| \leq 2 G D_{\mathrm{TV}} (P, Q)$.
\end{lemma}
\begin{proof}
    Since $\sum_h (P(h) - Q(h)) = 0$, for any constant $a$, we have $\mathbb{E}_P f - \mathbb{E}_Q f = \sum_h (P(h) - Q(h)) (f(h) - a)$.
    If $f$ is scalar, take $a = (\sup f + \inf f)/2$, so that $f - a \leq B/2$.
    Then
    \begin{equation}
        |\mathbb{E}_P f - \mathbb{E}_Q f| = \left|\sum_h (P(h) - Q(h)) (f(h) - a)\right| \leq \frac{B}{2} \sum_h \left|P(h) - Q(h)\right| = B D_{\mathrm{TV}} (P, Q).
    \end{equation}
    If $f$ is vector-valued, take $a = 0$.
    Then since $\|f \| \leq G$,
    \begin{equation}
        \|\mathbb{E}_P f - \mathbb{E}_Q f\| = \left\|\sum_h (P(h) - Q(h)) f(h)\right\| \leq G \sum_h \left|P(h) - Q(h)\right| = 2G D_{\mathrm{TV}} (P, Q).
    \end{equation}
\end{proof}

\begin{lemma}[Bound induced by prefix distribution change]\label{lemma:prefix-distribution-change}
    Under Assumption \ref{assumption3:bounded-loss-gradient}, for all $w \in \mathcal{W}$, $|\mathcal{L}_{t+1} (w) - \mathcal{L}_t (w)| \leq B D_{\mathrm{TV}}(\mu^{t+1}, \mu^{t})$.
\end{lemma}
\begin{proof}
    By Assumption \ref{assumption3:bounded-loss-gradient}, $\sup \ell(w;h) - \inf \ell(w;h) \leq B$.
    Then using Lemma \ref{lemma:change-of-measure},
    $|\mathcal{L}_{t+1} (w) - \mathcal{L}_t (w)| = |\mathbb{E}_{h \sim \mu^{t+1}} \ell(w;h) - \mathbb{E}_{h \sim \mu^{t}} \ell (w;h)| \leq B D_{\mathrm{TV}}(\mu^{t+1}, \mu^{t})$.
\end{proof}

\begin{lemma}
    Let
    \begin{equation}
        \bar{\beta} := \max_t \max \{ D_{\mathrm{TV}}(\mu^t, \mu^{Q_{w_t}}), D_{\mathrm{TV}} (\mu^t, \mu^{Q_{w_{t+1}}})\}.
    \end{equation}
    We can interpret $\bar{\beta}$ as staleness of the prefix distribution during its lifetime.
    Then at every prefix distribution refresh step $t$, $\mathcal{L}_{t+1}(w_{t+1}) - \mathcal{L}_t (w_{t+1}) \leq B \bar{\beta}$.
\end{lemma}
\begin{proof}
    At prefix distribution refresh step $t$, $\mu^{t+1} = \mu^{Q_{w_{t+1}}}$, 
    so by Lemma \ref{lemma:prefix-distribution-change}, $\mathcal{L}_{t+1}(w_{t+1}) - \mathcal{L}_t (w_{t+1}) \leq B D_{\mathrm{TV}}(\mu^{t}, \mu^{Q_{w_{t+1}}}) \leq B \bar{\beta}$.
\end{proof}

\subsection{Main Results}
Start with the following decomposition
\begin{equation}\label{eq:decomp-appendix}
    \mathcal{L}_{t+1}(w_{t+1}) - \mathcal{L}_t(w_t)  = \underbrace{\mathcal{L}_t(\tilde w_{t+1}) - \mathcal{L}_t(w_t)}_{\text{weight update}}   + \underbrace{\mathcal{L}_t (w_{t+1}) - \mathcal{L}_t(\tilde w_{t+1})}_{\Delta_t:\ \text{mask update}}  + \underbrace{\mathcal{L}_{t+1}(w_{t+1}) - \mathcal{L}_t (w_{t+1})}_{\xi_t:\ \text{rollout cache update}}.
\end{equation}
Under Assumption \ref{assumption1:smoothness} and for $\eta \leq 1/L$, by Lemma \ref{lemma:descent-lemma} we have
\begin{align*}
    \mathcal{L}_{t+1}(w_{t+1}) - \mathcal{L}_t(w_t) &= \mathcal{L}_t(\tilde w_{t+1}) - \mathcal{L}_t(w_t) + \Delta_t + \xi_t\\
                                                    &\leq -\frac{\eta}{2} \|g_t\|^2 + \Delta_t + \xi_t
\end{align*}
Taking summation from $t=0$ to $t=T-1$, we have
\begin{equation}
    \mathcal{L}_T (w_T) - \mathcal{L}_0 (w_0) \leq -\frac{\eta}{2} \sum_{t=0}^{T-1} \| g_t \|^2 + \sum_{t=0}^{T-1} (\Delta_t)_+ + \sum_{t=0}^{T-1} (\xi_t)_+
\end{equation}
or
\begin{equation}
    \frac{1}{T} \sum_{t=0}^{T-1} \| g_t \|^2 \leq \frac{2}{\eta} \left[ \frac{\mathcal{L}_0 (w_0)}{T} + \frac{1}{T} \sum_{t=0}^{T-1} (\Delta_t)_+ + \frac{1}{T} \sum_{t=0}^{T-1} (\xi_t)_+ \right]
\end{equation}
since $\mathcal{L}_T (w_T) \geq 0$.
Note that $\Delta_t = 0$ unless mask update (occurs every $S_{\mathrm{proj}}$ steps) happens at step $t$
and $\xi_t = 0$ unless rollout cache update (occurs every $S_{\mathrm{ref}}$ steps) happens at step $t$.
In each mask update step, $\Delta_t \leq \psi(\delta)$ by Corollary \ref{cor:opd_loss_trust_region_bound}.
Also, in every rollout cache update step $\xi_t \leq B \bar{\beta}$.
Since there are at most $T/S_{\mathrm{proj}}$ mask updates and $T/S_{\mathrm{ref}}$ rollout cache updates, we have the following bound:
\begin{equation}
    \frac{1}{T} \sum_{t=0}^{T-1} \| g_t \|^2 \leq \frac{2\mathcal{L}_0 (w_0)}{\eta T} + \frac{2 \psi(\delta)}{\eta S_{\mathrm{proj}}} + \frac{2 B \bar{\beta}}{\eta S_{\mathrm{ref}}}
\end{equation}
Summing up, we have the following result.
\begin{theorem}
    Under Assumption \ref{assumption1:smoothness}, Assumption \ref{assumption2:distribution-condition}, Assumption \ref{assumption3:bounded-loss-gradient}, the following bound holds:
    \begin{equation}
    \frac{1}{T} \sum_{t=0}^{T-1} \| g_t \|^2 \leq \frac{2\mathcal{L}_0 (w_0)}{\eta T} + \frac{2 \psi(\delta)}{\eta S_{\mathrm{proj}}} + \frac{2 B \bar{\beta}}{\eta S_{\mathrm{ref}}}
\end{equation}
\end{theorem}

\end{document}